\documentclass[10pt,twocolumn,letterpaper]{article}

\usepackage[pagenumbers]{cvpr} 

\usepackage{amsmath,amssymb}
\usepackage{tikz}
\usepackage{float}

\usepackage[T1]{fontenc}
\usepackage[utf8]{inputenc}
\usepackage{array,microtype}

\usepackage{todonotes}
\newcolumntype{P}[1]{>{\raggedright\arraybackslash}p{#1}}

\definecolor{cvprblue}{rgb}{0.21,0.49,0.74}
\usepackage[pagebackref,breaklinks,colorlinks,allcolors=cvprblue]{hyperref}

\title{Spatial Supervision from Reference Masks for 3D Hippocampal Segmentation under Limited Training Budgets}
\author{
Filippo Focaccia\textsuperscript{1},
Luca Bergamin\textsuperscript{2,3},
Fabio Aiolli\textsuperscript{3},
Giovanna Maria Dimitri\textsuperscript{4},
Andrea Tangherloni\textsuperscript{1}\\
\textsuperscript{1}Bocconi University, Milan, Italy\\
\textsuperscript{2}University of Turin, Turin, Italy\\
\textsuperscript{3}University of Padua, Padua, Italy\\
\textsuperscript{4}University of Milan, Milan, Italy
}

\begin{document}
\maketitle
\begin{abstract}
Hippocampal segmentation supports measurements of structure size and
shape, but expert annotations are costly and three-dimensional training
can be computationally demanding. We study whether geometry already
present in a small set of reference masks can make supervision more
effective under limited training budgets. Four auxiliary objectives
emphasize boundary membership, signed changes between neighboring
predictions, classwise signed distance, and depth-weighted class errors.
They require no additional annotations or inference-time geometry.
We evaluate fourteen combinations, including the baseline, across four datasets: the hippocampus task of the Medical Segmentation Decathlon (MSD), the Montreal Neurological Institute hippocampal subfield dataset (MNI-HISUB25), scans from the Alzheimer's Disease Neuroimaging Initiative (ADNI), and the Henry Ford Hospital (HFH) hippocampus dataset.
On each of the four datasets, we train four architectures from scratch and fine-tune the pretrained medical segmentation model MedSAM3.
Each condition uses three partitions and three optimization seeds.
On all four datasets, each architecture trained from scratch achieved higher mean validation Dice with at least one constraint combination than with its matched baseline.
Compared to their matched baselines, the highest-scoring constraint combinations improved relative mean validation Dice by approximately +1.2\% to +22\% across models trained from scratch and by +4.6\% to +7\% across the four MedSAM3 fine-tuning experiments.
The full set of comparisons shows that adding a spatial objective can reduce Dice and that higher overlap can recover missed tissue while increasing false positives.
The benefit of spatial supervision under limited training budgets depends on the architecture, dataset, and constraint combination.
\end{abstract}

\section{Introduction}
Semantic segmentation is a well-known, long-standing fundamental computer vision task that assigns a semantic label to each pixel in a 2D image or each voxel in a 3D volume.
Since the goal is to assign each pixel to a class rather than summarizing the whole input, it supports quantitative analysis of shape and extent across several domains, to name some, for instance: satellite imagery analysis~\cite{grilli2023kenn} and environmental monitoring~\cite{rahnemoonfar2021floodnet}. 
In the context of medical imaging, voxel-wise anatomical labels allow us to turn a scan, such as a Magnetic Resonance Imaging (MRI) volume, into regions whose volume and shape can be measured.
Automated segmentation systems can therefore support expert interpretation while reducing time spent on manual delineation.
Among other anatomical applications, hippocampal segmentation in brain MRI images is a prominent example.
The importance of the hippocampus is, in fact, crucial in several clinical applications.
For instance, longitudinal MRI studies have used hippocampal measurements to track atrophy in Alzheimer's disease and the progression of mild cognitive impairment~\cite{risacher2010longitudinal}, and hippocampal tail volume has been investigated as a predictor of antidepressant treatment outcome~\cite{nogovitsyn2020canbind}.
Such applications highlight the importance of accurate segmentation of the hippocampus and its sub-regions.
However, training anatomical segmentation models faces several practical issues.
First, annotated data are scarce because experts must trace boundaries across many slices while following a consistent annotation protocol~\cite{boccardi2015training}, a process that is slow, costly, and often involves multiple raters.
Second, segmentation accuracy often degrades/varies significantly when acquired on different scanners or under different protocols, or when trained on data from different populations~\cite{karani2018lifelong}.
Adapting a model to a specific cohort (e.g., children, older adults, or patients with rare conditions) requires, in fact, annotations from that cohort, which may be small by nature and are not always possible to be collected in large quantities.
Third, training 3D models from scratch on dense volumes requires computing resources that many hospitals and research centers, particularly in low-resource settings, cannot allocate.
As a result, only a few institutions can adapt these systems to local data in practice.
In this work, we study how to better exploit small annotated training sets under a fixed training budget, so that accurate models can be obtained with limited data and computing resources.
Neuro-symbolic methods are well suited to this setting.
By injecting task-specific background knowledge into learning, they have improved performance on computer vision tasks where such knowledge is available~\cite{donadello2017semantic}.
In particular, they express this knowledge as differentiable constraints added to the training objective~\cite{badreddine2022ltn,badreddine2023logltn,bergamin2025integrating}, guiding the model toward task-relevant properties. Hippocampal segmentation offers this kind of knowledge beyond voxel-level labels.
The label maps have a regular spatial structure in which each region forms a compact volume, most errors concentrate near region boundaries, label transitions follow anatomical geometry, and interior voxels greatly outnumber boundary voxels.
We encode these properties as four constraints computed from the reference masks:
\begin{enumerate}
    \item \textbf{Boundary-band membership} ($B$) emphasizes correct foreground and background assignments in a narrow band immediately inside and outside each boundary.
    \item \textbf{Signed edge consistency} ($E$) encourages differences between neighboring predictions to match the sign of the label transitions in the reference mask.
    \item \textbf{Classwise signed distance} ($S$) penalizes errors more heavily the farther they lie from the boundary of the corresponding class.
    \item \textbf{Depth-weighted class supervision} ($D$) balances the loss across depth layers within each region, so that layers containing many voxels do not dominate the objective because of their size alone.
\end{enumerate}
These constraints work together with the standard supervised loss.
They are computed from existing annotations during training only and add no input or cost at inference time.
The logical formulation gives a common way to express which spatial relations a prediction should satisfy. Our experiments measure how much supervision each relation adds when the available annotations and training budget are fixed. We evaluate fourteen combinations, including the baseline, on four hippocampal segmentation datasets: the hippocampus task of the Medical Segmentation Decathlon (MSD)~\cite{antonelli2022msd}, the Montreal Neurological Institute hippocampal subfield dataset (MNI-HISUB25)~\cite{kulaga2015subfields}, the Alzheimer's Disease Neuroimaging Initiative (ADNI)~\cite{harpReleasedLabels,boccardi2015training}, and the Henry Ford Hospital (HFH) dataset~\cite{jafari2011hippocampal}.
Exploratory comparisons showed no consistent gain from adding edge consistency to the baseline or to signed-distance supervision alone. We therefore omitted these two combinations from the replicated experiments.
In particular, we retrain four architectures, namely nnU-Net~\cite{isensee2021nnunet}, 3D U-Net~\cite{cicek2016unet}, UNETR~\cite{hatamizadeh2022unetr}, and SwinUNETR~\cite{hatamizadeh2022swin}, and we also fine-tune the pretrained MedSAM3 model~\cite{liu2025medsam3}.
In general, adding constraints to the training objective improves segmentation accuracy across datasets and architectures.
Thus, our main contributions are as follows:
\begin{itemize}
    \item We formulate four differentiable spatial constraints for 3D segmentation, derived from reference masks, with no inference cost.
    \item We evaluate fourteen combinations, including the baseline, on each of four datasets using four architectures trained from scratch and a pretrained MedSAM3 model adapted to each dataset.
    \item We report all fourteen combinations evaluated across partitions and seeds and compare each constrained objective with its matched baseline. For models trained from scratch, we measure the gain from boundary-band supervision alone and the additional contributions of edge, signed-distance, and depth supervision when boundary bands are present.
    \item We carefully analyze the trade-off between foreground errors and class-assignment errors, report validation results at the end of the fixed budget, and account for objective selection.
\end{itemize}
\section{Related Work}

\paragraph{Segmentation architectures.}
The 3D U-Net~\cite{cicek2016unet} and the self-configuring nnU-Net framework~\cite{isensee2021nnunet} are well-known baselines for tasks related to volumetric medical image segmentation \cite{mo2022review,jadon2020survey,liu2019recent}.
In 
UNETR~\cite{hatamizadeh2022unetr} and Swin UNETR~\cite{hatamizadeh2022swin} architectures, we replace the convolutional encoder with a transformer module.
In our experiments, we train each architecture with fixed configurations and a short budget to compare training objectives within the same architecture. Given these architectural constraints, our results may not match fully optimized implementations. Still, they present a novel and important solution for real-world use cases, applications, and scenarios (where budget might be constrained). 
Moreover, to further reduce training time, we used pretrained models. 
Pretrained foundation models offer an alternative to training from scratch.
In our case, we adapt MedSAM3~\cite{liu2025medsam3} with low-rank adaptation (LoRA)~\cite{hu2021lora}. To make the experiment more realistic, we assumed we had no control over the pretraining data fed to the architectures used, and we also assumed the training budget covers only the fine-tuning steps, excluding pretraining costs. 

\paragraph{Spatial and logical supervision.}
Several losses add spatial structure to segmentation training without changing the architecture.
Giving extra weight to labels near boundaries also has some precedent in the original U-Net, which identifies relevant pixels separating \textit{touching} cells~\cite{ronneberger2015unet}.
Zhou \etal~\cite{zhou2023narrowband} construct inner and outer bands around the predicted boundary.
Karimi and Salcudean~\cite{karimi2020hausdorff} developed losses that approximate the Hausdorff distance to penalize large boundary errors.
Boundary loss~\cite{kervadec2021boundary} weights each prediction by the signed distance map of the reference mask, so that errors are penalized in proportion to their distance from the boundary. Our classwise signed distance term ($S$) follows this construction and subtracts a constant that depends only on the reference mask. Neuro-symbolic methods express prior knowledge as logical rules. The semantic loss of Xu \etal~\cite{xu2018semantic} penalizes a network according to the probability it assigns to outputs that satisfy a given logical constraint.
In particular, Logic Tensor Networks (LTN) inject soft logical rules into differentiable predictions~\cite{badreddine2022ltn}.
Bergamin \textit{et al.}~\cite{bergamin2025integrating} apply LTN-based knowledge to hippocampal segmentation, imposing global anatomical constraints on the predicted hippocampal segmentation. Our constraints act locally, providing supervision to individual voxels and neighboring voxel pairs based on the geometry of each reference mask. 
Pipitone \etal~\cite{pipitone2014multiatlas} used a small set of manually labeled atlases to segment the hippocampus and its subfields by registration and label fusion. In our setting, the few available masks provide both class labels and spatial targets for training a segmenter.

\paragraph{Weighting auxiliary losses.}
The weight of a loss term controls how much its gradient contributes to updating the model parameters.
Because gradients directly affect training, several methods can ensure gradient-based optimization proceeds smoothly.
One popular example is gradient clipping, which limits the size of the combined gradient at each step~\cite{pascanu2013difficulty}.
Esser \etal~\cite{esser2021taming} adjust an auxiliary loss weight during training using a gradient norm ratio.
Our approach is closer to Marsden's fixed weighting~\cite{marsden2019crowd}: we estimate the weights once, comparing each new term with the base loss and any terms already weighted.
This avoids repeated gradient measurements during training. 
The trade-off is that the weights depend on the calibration order, and relative gradient magnitudes can change as training progresses.
We are not employing techniques such as primal--dual multiplier adjustment~\cite{cotter2019optimization}, e.g., to counteract constraint violations.
\section{Method}

\label{sec:method}
We consider 3D image crops, \textit{i.e.}, subvolumes of each original scan each represented by an array of size $N_1\times N_2\times N_3$.
Thus, a voxel is one element of this array, identified by a triple $v=(i,j,k)$. 
The set of all voxel indices is
\begin{equation*}
    \Omega = \{1,\ldots,N_1\}\times
         \{1,\ldots,N_2\}\times
         \{1,\ldots,N_3\}.
\end{equation*}
At each voxel $v\in\Omega$, the reference mask assigns a class label $y(v)\in\{0,\ldots,C\}$, where $0$ denotes background while $C$ is the number of foreground classes.
{
The auxiliary losses use the mask in different, complementary ways: to emphasize voxels just inside or outside the hippocampal boundary, promote supervision where adjacent labels shift, weight errors by distance to the corresponding class boundary, and balance how errors spread across depth layers.
We drew on patterns in baseline predictions to shape four types of spatial supervision. Baseline predictions frequently missed hippocampal tissue just inside the marked contour or captured background just outside it.
}
{Boundary-band membership ($B$) directs attention toward these two areas.
We also noted isolated voxel errors within correct neighbors, so we introduced edge consistency ($E$) to align neighboring predictions with the reference mask.
Early in training, many errors occurred far from the relevant class boundary, so classwise signed distance ($S$) assigns them greater weight.
Finally, sparsely filled depth layers had little impact on the voxel-averaged loss even when their boundaries were weak; depth-weighted supervision ($D$) increases their influence by first averaging errors within each layer.
We propose a general objective $\mathcal L$ that can be expanded with extra spatial constraints expressed as differentiable losses.
Let $J\subseteq\{B,E,S,D\}$ be the set of constraints selected for training, and let $\mathcal L_j$ be the loss for constraint $j$.
The training objective, at optimization step $t$, is thus:
\begin{equation}
    \mathcal L(t)=\mathcal L_{\rm seg}+\sum_{j\in J}\lambda_j g_j(t)\mathcal L_j.
\end{equation} where $\mathcal L_{\rm seg}$ is a supervised segmentation loss, and setting $J=\varnothing$ recovers the baseline loss.
We estimate $\lambda_j$ from gradient magnitudes on training examples and hold it fixed after calibration (see Appendix~\ref{app:protocol}).
The activation factor $g_j(t)\in[0,1]$ controls how much of the calibrated weight for term $j$ is applied at optimizer update $t$, based on the training protocol described in Appendix~\ref{app:protocol}.
{
The term remains inactive, with $g_j(t)=0$, until the validation performance exceeds a predefined threshold (\textit{e.g.}, validation Dice exceeds 0.4).
Once this threshold is reached, $g_j(t)$ increases linearly from 0 to 1 over the specified number of updates.
}


\begin{figure}[t]
\centering
\includegraphics[width=0.9\linewidth]{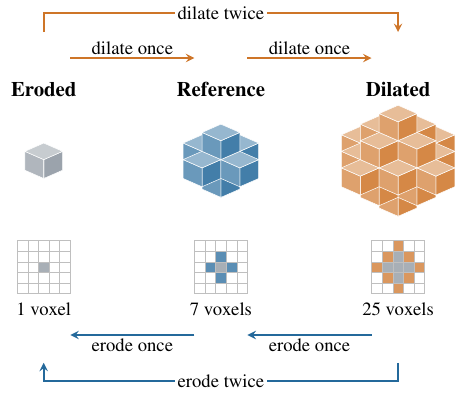}
\caption{Exemplification of the dilation (left-to-right) and erosion (right-to-left) processes.
The leftmost volume represents the inner band of the area on the right of the rightmost volume, corresponding to a two-step dilation process.}
\label{fig:morphology}
\end{figure}

\begin{figure}[t]
\centering
\newcommand{\bandcolumn}[2]{%
  \begin{minipage}[t]{.325\columnwidth}
    \centering
    \includegraphics[
      viewport={#1 145 #2 267},clip,width=\linewidth
    ]{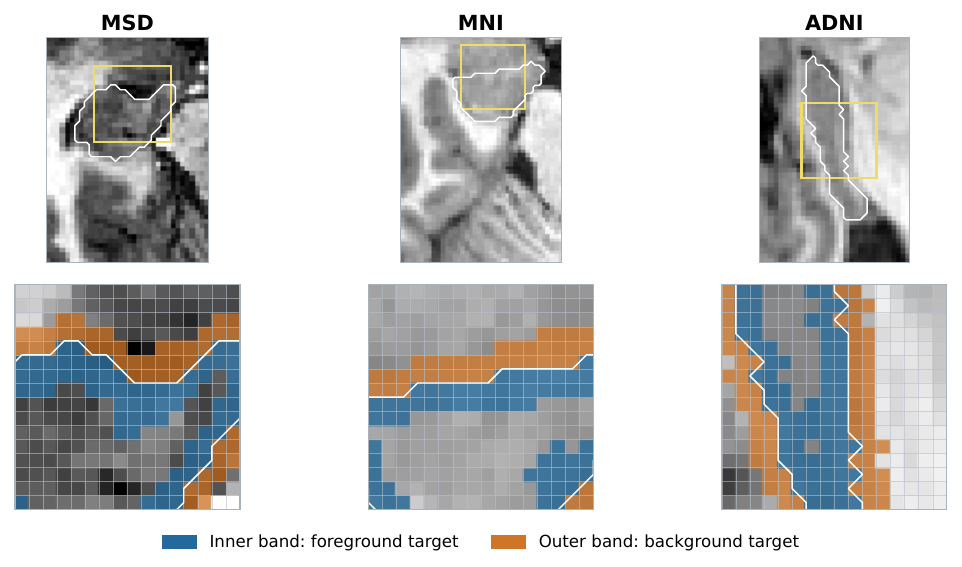}\par
    \nointerlineskip\vspace{1pt}%
    \includegraphics[
      viewport={#1 27 #2 136},clip,width=\linewidth
    ]{figures/dataset_boundary_bands.pdf}
  \end{minipage}%
}
\bandcolumn{6.5}{116.5}\hfill
\bandcolumn{176}{286}\hfill
\bandcolumn{345.5}{455.5}
\caption{Boundary-band supervision on reference annotations from MSD, MNI, and ADNI.
Top: the foreground union outlined in white; yellow boxes locate the enlarged views below.
Bottom: inner bands (blue) receive foreground targets and outer bands (orange) receive background targets. 
}
\label{fig:bands}
\end{figure}

\subsection{Boundary-band membership ($B$)} 
A model may identify the hippocampus yet outline its border too far inward or outward.
In either case, much of the crop can be labeled correctly,
with the errors concentrated near the boundary.
We therefore add a geometric loss that focuses on voxels just inside and outside the annotated region.
The inner band contains voxels that the model should include, while the outer band contains voxels that it should leave out.
For models trained from scratch, the boundary and edge losses treat all hippocampal labels as a single foreground region. At voxel $v$, $h(v)=\mathbf{1}[y(v)>0]$ indicates membership in this region, and $q(v)=\sum_{c=1}^{C}p_c(v)$ is the predicted probability of membership.
With $M=\{v:h(v)=1\}$, two iterations of six-connected erosion and dilation~\cite{haralick1987morphology} define
\begin{equation}
    B_{\rm in}=M\setminus\operatorname{Erode}^2(M),\quad
    B_{\rm out}=\operatorname{Dilate}^2(M)\setminus M.
\end{equation}
Figure~\ref{fig:morphology} depicts how erosion and dilation work, while Figure~\ref{fig:bands} shows the two bands on reference masks from MSD, MNI, and ADNI.
The boundary-band membership loss is defined as a macro-average of the foreground cross-entropy over the inner band and the background cross-entropy over the outer band, as follows:
\begin{equation*}
    \mathcal L_B=-\frac12\left[
    \frac{\sum_{v\in B_{\rm in}}\log q(v)}{|B_{\rm in}|+\varepsilon}
    +\frac{\sum_{v\in B_{\rm out}}\log(1-q(v))}{|B_{\rm out}|+\varepsilon}
    \right],
\end{equation*}
where $\varepsilon=10^{-6}$ prevents division by zero. 

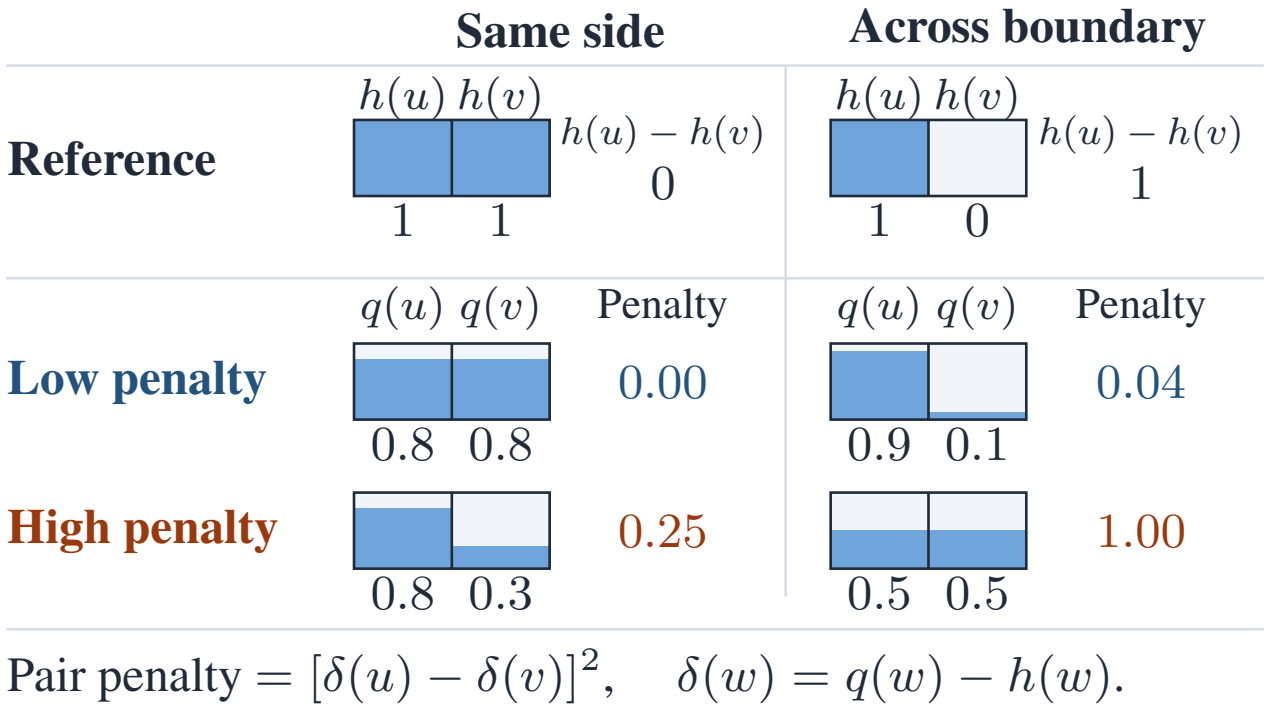
\begin{figure}[t!]
\centering
\begingroup
\definecolor{edgeInk}{HTML}{202A38}
\definecolor{edgeRule}{HTML}{D5DCE5}
\definecolor{edgeEmpty}{HTML}{F1F5F9}
\definecolor{edgeFill}{HTML}{70A5DB}
\definecolor{edgeLow}{HTML}{23527C}
\definecolor{edgeHigh}{HTML}{9B390E}

\newcommand{\edgeVoxel}[2]{%
  \pgfmathsetmacro{\edgeFillHeight}{.49*(#2)}%
  \begin{scope}[xshift=#1cm]
    \fill[edgeEmpty] (0,0) rectangle (.63,.49);
    \fill[edgeFill] (0,0) rectangle (.63,\edgeFillHeight);
    \node[anchor=north,inner sep=0pt] at (.315,-.047) {$#2$};
  \end{scope}%
}

\newcommand{\edgePair}[4]{%
  \begin{scope}[shift={(#1,#2)}]
    \edgeVoxel{0}{#3}
    \edgeVoxel{.63}{#4}
    \draw[line width=.48pt] (0,0) rectangle (1.26,.49)
      (.63,0) -- (.63,.49);
  \end{scope}%
}

\resizebox{\columnwidth}{!}{%
\begin{tikzpicture}[
  draw=edgeInk,
  text=edgeInk,
  font=\small,
  left label/.style={anchor=west,inner sep=0pt,font=\small\bfseries},
  column heading/.style={inner sep=0pt,font=\small\bfseries},
  value heading/.style={inner sep=0pt,font=\footnotesize},
  penalty/.style={inner sep=0pt},
]
  \node[column heading] at (3.57,3.59) {Same side};
  \node[column heading] at (6.58,3.59) {Across boundary};
  \draw[edgeRule,line width=.45pt] (0,3.36) -- (8.1,3.36);
  \draw[edgeRule,line width=.45pt] (5.02,-.06) -- (5.02,3.36);

  \node[left label] at (0,2.76) {Reference};

  \node[value heading] at (2.555,3.15) {$h(u)$};
  \node[value heading] at (3.185,3.15) {$h(v)$};
  \node[value heading] at (5.625,3.15) {$h(u)$};
  \node[value heading] at (6.255,3.15) {$h(v)$};
  \edgePair{2.24}{2.52}{1}{1}
  \edgePair{5.31}{2.52}{1}{0}
  \node[value heading] at (4.23,2.92) {\scalebox{.88}{$h(u)-h(v)$}};
  \node[value heading] at (7.31,2.92) {\scalebox{.88}{$h(u)-h(v)$}};
  \node at (4.23,2.60) {$0$};
  \node at (7.31,2.60) {$1$};

  \draw[edgeRule,line width=.45pt] (0,1.99) -- (8.1,1.99);
  \node[value heading] at (2.555,1.80) {$q(u)$};
  \node[value heading] at (3.185,1.80) {$q(v)$};
  \node[value heading] at (5.625,1.80) {$q(u)$};
  \node[value heading] at (6.255,1.80) {$q(v)$};
  \node[value heading] at (4.23,1.80) {Penalty};
  \node[value heading] at (7.31,1.80) {Penalty};

  \node[left label,text=edgeLow] at (0,1.32) {Low penalty};
  \edgePair{2.24}{1.08}{0.8}{0.8}
  \edgePair{5.31}{1.08}{0.9}{0.1}
  \node[penalty,text=edgeLow] at (4.23,1.32) {$0.00$};
  \node[penalty,text=edgeLow] at (7.31,1.32) {$0.04$};

  \node[left label,text=edgeHigh] at (0,.36) {High penalty};
  \edgePair{2.24}{.12}{0.8}{0.3}
  \edgePair{5.31}{.12}{0.5}{0.5}
  \node[penalty,text=edgeHigh] at (4.23,.36) {$0.25$};
  \node[penalty,text=edgeHigh] at (7.31,.36) {$1.00$};

  \draw[edgeRule,line width=.45pt] (0,-.27) -- (8.1,-.27);
  \node[anchor=west,inner sep=0pt] at (0,-.57) {Pair penalty $=[\delta(u)-\delta(v)]^2$,
    \quad $\delta(w)=q(w)-h(w)$.};
\end{tikzpicture}%
}
\endgroup
\caption{Edge consistency for two face-sharing voxels $u$ and $v$.
Each column shows two predictions for the same reference pair.
The penalty is small when the predicted change $q(u)-q(v)$ is close to the reference change $h(u)-h(v)$.}
\label{fig:edge-consistency-example}
\end{figure}

\subsection{Edge consistency ($E$)}

Two adjacent voxels within an annotated area are likely to share comparable membership probabilities. By contrast, the probability should decline from an interior voxel to an exterior one across the boundary.
The edge consistency loss checks both cases by comparing changes in predicted probabilities with changes in ground-truth labels.
We want the predicted probability to change from one voxel to the next in the same way as the ground-truth.
Thus, we consider pairs of voxels $u, v \in B_{\text{in}} \cup B_{\text{out}}$ that share a face.
Let $\mathcal E_B$ be the set of all such pairs. 
At any voxel $v$, the residual $\delta(v)=q(v)-h(v)$ tells us how much the predicted probability $q(v)$ is above or below the reference value $h(v)$.
When two voxels $u$ and $v$ have the same residuals, their predicted change $q(u)-q(v)$ matches the reference change $h(u)-h(v)$.
Figure~\ref{fig:edge-consistency-example} illustrates this distinction.
We define the edge-consistency loss as
\begin{equation}
    \mathcal L_E=\frac1{|\mathcal E_B|}
    \sum_{\{u,v\}\in\mathcal E_B}[\delta(u)-\delta(v)]^2.
\end{equation}
This edge term adds a requirement on neighboring predictions
near the boundary.
Specifically, when two voxels have the same reference label, it encourages their predicted probabilities to be similar
Conversely, when the two voxels disagree, it encourages the foreground probability to drop from the inside voxel to the outside voxel. 

\subsection{Classwise signed distance ($S$)}
An additional source of information concerns the spatial distribution of segmentation errors.
More precisely, errors should be weighted more heavily when they occur far from each class boundary.
Inspired by the boundary loss~\cite{kervadec2021boundary},  predictions are weighted by their signed distance from a reference boundary. 
Specifically, a distance map for each foreground class is used, so the loss also penalizes confusion among hippocampal subregions. Let $y_c(v)=\mathbf{1}[y(v)=c]$ indicate whether voxel $v$ belongs to class $c$ in the annotated mask.
The metric
\begin{equation}
    d_c(v) =
\min_{\substack{u\in\Omega\\ y_c(u)\ne y_c(v)}}
  \lVert v-u\rVert_2,
\end{equation} measures the Euclidean distance from the center of $v$ to the nearest voxel center of a different class.
We cap the distance at eight voxels and divide by eight.
The resulting map $\phi_c$ can be formalized as follows:
\begin{equation}
\phi_c(v) =
  \bigl(1-2y_c(v)\bigr)
  \frac{\min\{d_c(v)-\tfrac12,\,8\}}{8}.
\end{equation} where the value $\frac12 $ is used to denote the half-voxel convention to take into account the offset between the voxel center and the shared face. 
The term derived from the boundary loss is retained and averaged across foreground classes and voxels, yielding  
\begin{equation}  
\mathcal{L}_S = \frac{1}{C\,|\Omega|} \sum_{c=1}^{C} \sum_{v \in \Omega} [p_c(v) - y_c(v)] \phi_c(v).  
\end{equation}  
For a voxel within class $c$, the missing probability $1 - p_c(v)$ is penalized.
For a voxel outside the class, we penalize the assigned probability $p_c(v)$.
In both instances, the error is weighted by the distance term $|\phi_c(v)|$.

\subsection{Depth-weighted class supervision ($D$)}

The annotation process for 3D medical volumes generally proceeds in layers, which a human evaluator reviews sequentially and segments manually~\cite {harpReleasedLabels}.
A single contour on a 2D plane can naturally count more or fewer voxels depending on the area selected.
As a consequence, averaging all of the errors present in the full volume can be misleading, as more total weight would be given to layers containing more selected voxels.
We instead consider an additional cross-entropy term for each
layer and then take a weighted average of the layer losses. To do so, we retain all foreground and background voxels within eight coordinate units of the foreground mask.
We group these voxels into layers of width two according to their signed perpendicular distance from the longitudinal plane defined in Appendix~\ref{app:geometry}. Let $D_b$ be the set of selected voxels in a nonempty layer $b$ and $w_b=\min\{|D_b|/64,1\}$ its weight.
We define
\begin{equation}
    \mathcal L_D =
    \frac{1}{\sum_b w_b}
    \sum_b w_b
    \left[-\frac{1}{|D_b|}\sum_{v\in D_b}\log p_{y(v)}(v)\right].
    \end{equation}
We first average the voxel losses within each layer.
Layers with at least 64 selected voxels then receive equal total weight, while layers with fewer than 64 receive a fraction $\lvert D_b\rvert/64$ of that weight.
\section{Experiments and Results}
\label{sec:experiments}
\subsection{Data and training strategy}

\paragraph{Datasets.}
When training from scratch, we apply three partitions across each of four datasets.
The hippocampus task within the Medical Segmentation Decathlon (MSD)~\cite{antonelli2022msd} comprises 260 annotated volumes, providing distinct labels for the anterior and posterior hippocampus.
Each partition uses $10$ training crops and $52$ validation crops.
For the Alzheimer's Disease Neuroimaging Initiative (ADNI), we use $270$ hippocampal crops from $135$ subjects annotated under the harmonized protocol~\cite{harpReleasedLabels}.
Each partition uses $10$ training crops from $5$ subjects and $54$ validation crops from $27$ subjects.
The Montreal Neurological Institute hippocampal subfield dataset (MNI-HISUB25)~\cite{kulaga2015subfields} provides $50$ crops from $25$ subjects.
Its three foreground labels cover Cornu Ammonis fields 1--3 (CA1--3) as a group, the subiculum, and Cornu Ammonis field $4$ ($CA4$) together with the dentate gyrus.
Each partition uses $20$ training crops from $10$ subjects and $10$ validation crops from $5$ subjects.
Preliminary experiments training from scratch on MNI data with 10 crops showed substantial seed-dependent instability, with some runs failing to segment one subfield entirely.
For example, Swin UNETR's Dice score for CA4/dentate gyrus varied from 68.1\% to 0\% across seeds on the same partition. Because other mitigation strategies were unsuccessful, we increased the number of training crops to 20 to improve stability.

The Henry Ford Hospital (HFH) dataset~\cite{jafari2011hippocampal} provides $25$ labeled subjects and $25$ unlabeled test subjects.
We use the labeled subjects for binary hippocampal segmentation, extracting one crop per hippocampus centered on its reference annotation.
Each partition uses 10 training crops from 5 subjects and 10 validation crops from 5 other subjects.
{
We evaluate foreground Dice scores on the cropped grid, using subject-level partitioning for ADNI, MNI-HISUB25, and HFH to keep both hippocampal crops from each subject together, and crop-level partitioning for MSD.
}
Table~\ref{tab:training-budgets} summarizes the number of training crops per partition and the optimization budget per run.
\begin{table}[t]
    \centering\small
    \setlength{\tabcolsep}{3pt}
    \begin{tabular}{@{}lrrrr@{}}
    \toprule
    & \multicolumn{2}{c}{From scratch} & \multicolumn{2}{c}{MedSAM3} \\
    \cmidrule(lr){2-3}\cmidrule(l){4-5}
    Dataset & Crops & GFLOP cap & Crops & Updates \\
    \midrule
    MSD         & 10 & 31,976.45 &  5 & 200 \\
    MNI-HISUB25 & 20 & 53,305.11 & 10 & 400 \\
    ADNI        & 10 & 31,976.45 &  2 & 200 \\
    HFH         & 10 & 31,976.45 & 10 & 125 \\
    \bottomrule
    \end{tabular}
    \caption{Training crops per partition and optimization budget per run. For training from scratch, the ceiling is expressed in billions of floating-point operations (GFLOPs), with calibration counted separately. For MedSAM3, the budget is the number of optimizer updates.}
    \label{tab:training-budgets}
\end{table}

\paragraph{Training from scratch.}
For each of the four architectures, we evaluate fourteen combinations, including the baseline, on three partitions with three optimization seeds per partition.
This gives 504 final-checkpoint evaluations per dataset.
{
Exploratory comparisons of edge consistency ($E$) against the baseline and $E+S$ against signed-distance supervision ($S$) showed no consistent validation Dice improvements across datasets and models.
We therefore excluded these configurations from the fourteen reported objectives, retaining all others, including those that reduced Dice.
Figure~\ref{fig:attribution} summarises each constraint's contribution, with complete scores in Appendix~\ref{app:full}.
}
{
MNI-HISUB25 has three foreground classes, the most among the four datasets.
In each five-subject pilot partition, CA1--3 occupied approximately six times as many voxels as CA4/dentate gyrus. 
Poor baseline overlap for some subfields motivated increasing the training set to ten subjects (20 crops) per partition. 
Baseline Dice also improved later in training, at different update times across seeds.
We therefore increased the MNI-HISUB25 training budget from 32.0 to 53.3 trillion floating-point operations (32,000 to 53,300 GFLOPs) to compare objectives once the baselines began delineating the subfields (see Table~\ref{tab:training-budgets}).
}
Within each dataset, all four architectures and all fourteen combinations shared the same budget.
{
For all $64^3$-voxel inputs, the budget includes the forward pass, active losses, backward pass, and optimizer step, with loss-coefficient calibration costs reported separately.
}
{
We compare objectives within each architecture–dataset pair under identical preprocessing and augmentation, evaluating the final checkpoint without early stopping or validation-based model selection.
}

\paragraph{MedSAM3 adaptation.}
{
We adapt MedSAM3 to all four datasets from the released medical weights by freezing the backbone and training only the low-rank adaptation (LoRA) parameters.
Each objective is evaluated across three partitions and three optimization seeds per partition, with a fixed number of updates per dataset (Table~\ref{tab:training-budgets}).
}

\paragraph{Evaluation and model selection.}
{
For each foreground class, we compute Dice as $2|P\cap G|/(|P|+|G|)$, where $P$ and $G$ denote the predicted and reference voxel sets, respectively.
We report the mean Dice across the two MSD regions and three MNI-HISUB25 subfields, and the single-class hippocampal Dice for ADNI and HFH.
Scores are averaged hierarchically across validation crops, seeds, and equally weighted partitions, with $\pm$ indicating the sample standard deviation across the three partition means.
}
Gains are computed between runs that share the same partition and seed, before rounding.
{
Note that each table highlights the objective with the highest mean validation Dice.
}

\subsection{Spatial supervision when training from scratch}

\begin{table}[t]
    \centering\small
    \setlength{\tabcolsep}{4pt}
    \begin{tabular}{@{}lrrlr@{}}
        \toprule
            \textbf{Model} & \textbf{Base} & \textbf{Selected} &
            \textbf{Terms} & \textbf{Gain} \\
        \midrule
            \multicolumn{5}{@{}l}{\textit{Dataset:} \textbf{MSD}} \\
            nnU-Net   & $62.5\pm7.4$ & $72.7\pm2.6$ & $B{+}S{+}D$     & $+10.2$ \\
            SwinUNETR & $54.0\pm1.5$ & $66.0\pm1.0$ & $B{+}E{+}S{+}D$ & $+12.0$ \\
            UNETR     & $54.7\pm0.5$ & $60.1\pm0.3$ & $B{+}E{+}S$     & $+5.4$ \\
            3D U-Net  & $73.8\pm1.1$ & $80.0\pm0.6$ & $B{+}E{+}D$     & $+6.2$ \\
        \midrule
            \multicolumn{5}{@{}l}{\textit{Dataset:} \textbf{MNI}} \\
            nnU-Net   & $76.0\pm1.1$ & $76.9\pm1.4$ & $B{+}E{+}S{+}D$ & $+0.9$ \\
            SwinUNETR & $74.3\pm1.1$ & $75.9\pm1.1$ & $B{+}E{+}D$     & $+1.6$ \\
            UNETR     & $65.7\pm1.3$ & $66.7\pm1.4$ & $B{+}E{+}D$     & $+1.1$ \\
            3D U-Net  & $62.1\pm1.1$ & $68.7\pm0.6$ & $B{+}E{+}S{+}D$ & $+6.6$ \\   
        \midrule
            \multicolumn{5}{@{}l}{\textit{Dataset:} \textbf{ADNI}} \\
            nnU-Net   & $75.7\pm1.5$ & $76.7\pm1.4$ & $B{+}S{+}D$     & $+1.0$ \\
            SwinUNETR & $68.7\pm2.9$ & $73.0\pm2.3$ & $B{+}E{+}D$     & $+4.3$ \\
            UNETR     & $56.3\pm2.4$ & $60.5\pm1.4$ & $B{+}E{+}S{+}D$ & $+4.2$ \\
            3D U-Net  & $69.6\pm3.1$ & $75.2\pm2.6$ & $B{+}E{+}D$     & $+5.5$ \\
        \midrule
            \multicolumn{5}{@{}l}{\textit{Dataset:} \textbf{HFH}} \\
            nnU-Net   & $73.6\pm3.3$ & $75.3\pm3.1$ & $E{+}D$         & $+1.7$ \\
            SwinUNETR & $70.6\pm3.4$ & $72.9\pm2.8$ & $B{+}S{+}D$     & $+2.3$ \\
            UNETR     & $57.7\pm2.7$ & $63.9\pm4.2$ & $B{+}D$         & $+6.2$ \\
            3D U-Net  & $57.9\pm2.2$ & $62.9\pm4.3$ & $B{+}E{+}D$     & $+5.1$ \\
        \bottomrule
    \end{tabular}
    \caption{Final-budget foreground Dice (\%) for models trained from scratch, reported as mean $\pm$ SD across three seed-averaged fold means. For each architecture–dataset pair, we report the best validation objective among 14 tested combinations and its paired gain over baseline (percentage points). We use the same validation data for selection and evaluation. Appendix~\ref{app:errors} provides fold-level gains and improving-pair counts. MNI uses a larger training budget and different training recipes.}
    \label{tab:scratch}
\end{table}

Adding loss terms to the considered models generally improves performance; careful selection, tuned for each model and dataset considered, can boost performance even more. We report experimental results in each dataset.

\paragraph{MSD.}
{
At least one constrained objective improves mean Dice over the baseline for every architecture (Table~\ref{tab:scratch}). nnU-Net improves from 62.52\% to 72.67\% with $B+S+D$, Swin UNETR from 54.04\% to 66.00\% with all four constraints, UNETR reaches 60.07\% with $B+E+S$, and 3D U-Net achieves the highest absolute Dice (80.00\%) with $B+E+D$.
Swin UNETR shows the largest paired gain ($+11.97$ percentage points), while each architecture's best objective improves Dice across all nine matched runs.
}

\paragraph{MNI.}
{
nnU-Net achieves the highest mean Dice, increasing from 75.98\% to 76.90\% with all four constraints, with improvements in eight of nine matched runs.
Swin UNETR and UNETR perform best with $B+E+D$, gaining 1.59 and 1.07 percentage points, respectively, while 3D U-Net gains 6.57 points with all four constraints, reaching 68.72\%.
All nine matched runs improve for these three architectures. 
Appendix~\ref{app:mni} reports per-subfield and union Dice scores.
}

\paragraph{ADNI.}
{
Selected objectives yield gains ranging from 1.03 points for nnU-Net to 5.54 points for 3D U-Net. nnU-Net achieves the highest Dice (76.69\%), followed by 3D U-Net (75.18\%), Swin UNETR (73.03\%), and UNETR (60.46\%).
All nine matched runs improve for every architecture.
}

\paragraph{HFH.}
{
UNETR achieves the largest gain ($+6.21$ points), improving from 57.67\% to 63.88\% with $B+D$, followed by 3D U-Net ($+5.06$ points, reaching 62.91\%) with $B+E+D$.
Both improve across all nine matched runs.
Swin UNETR reaches 72.92\% with $B+S+D$ ($+2.34$ points), while nnU-Net achieves the highest Dice (75.32\%) with $E+D$ ($+1.70$ points).
Both improve in eight of nine matched runs.
}

\begin{figure*}[t]
    \centering
    \includegraphics[width=.98\textwidth]{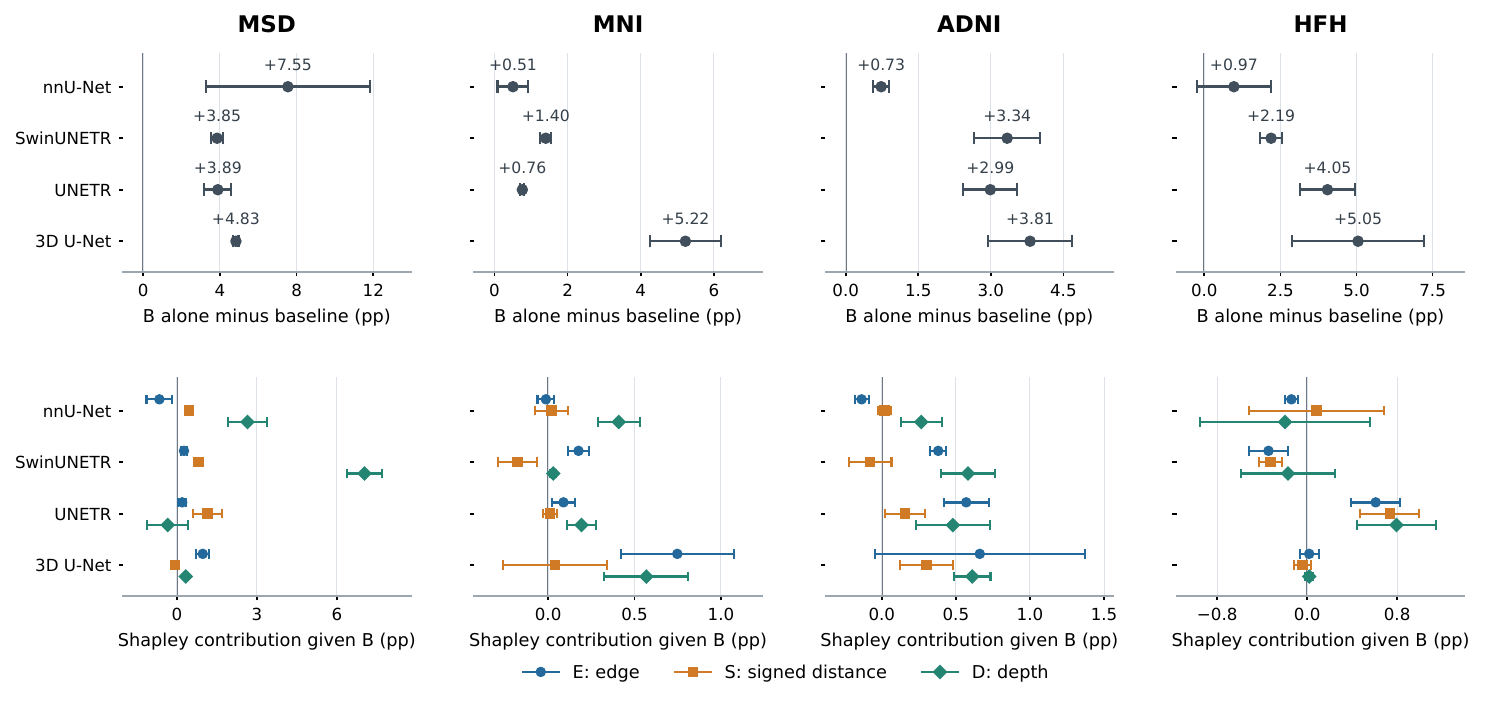}
    \caption{Effect of individual constraints on Dice (percentage points) across datasets and architectures.
    Top: gain from adding $B$ to the baseline. Bottom: conditional Shapley contributions of $E$, $S$, and $D$ with $B$ fixed, summing to the Dice difference between $B+E+S+D$ and $B$. The top-row gains are not Shapley values. Points indicate means, and whiskers show the standard deviation across three partition means. Axis ranges vary by panel. Contributions reflect combination-specific calibration and activation schedules. Figure~\ref{fig:ablation} shows all objective gains; Appendix~\ref{app:attribution} provides the attribution formula and complete values.}
    \label{fig:attribution}
\end{figure*}

\subsection{Which terms matter?}
\label{sec:terms}
{
Adding $B$ improves mean Dice across all architectures and datasets trained from scratch. Figure~\ref{fig:attribution} separates the gain from $B$ alone from the conditional contributions of $E$, $S$, and $D$.
On MSD, $B$ raises nnU-Net from 62.52\% to 70.07\%, whereas $S$ alone reduces it to 60.48\%.
For Swin UNETR, $D$ alone improves Dice from 54.04\% to 62.28\%, with combinations reaching 66.00\%. 
However, additional constraints do not always improve performance: UNETR on MSD achieves 60.07\% with $B+E+S$ versus 59.60\% with all four constraints, while Swin UNETR on ADNI reaches 73.03\% with $B+E+D$ versus 72.94\% with all four.
These small differences do not establish a uniquely optimal combination across different model settings and data sources.
}


To quantify contributions beyond $B$, we compute conditional Shapley values for $E$, $S$, and $D$ over the eight observed combinations containing $B$.
On MSD, $D$ contributes +7.04 Dice points for Swin UNETR, compared with $+0.27$ for $E$ and $+0.81$ for $S$. 
On MNI, 3D U-Net gains +5.22 points from $B$ alone, with conditional contributions of $+0.75$, $+0.04$, and $+0.57$ from $E$, $S$, and $D$, respectively.
For nnU-Net on MNI, $D$ contributes $+0.41$ points, while $E$ and $S$ contribute approximately zero.
Overall, contributions vary across architectures and datasets, with negative effects retained in Figure~\ref{fig:attribution}.
These attributions reflect both the constraints and their combination-specific calibration.
Appendix~\ref{app:attribution} provides additional details on the analysis. 

\begin{table}[t]
    \centering\small
    \setlength{\tabcolsep}{4pt}
    \begin{tabular}{@{}lrlrr@{}}
        \toprule
            \textbf{Data} & \textbf{Baseline} & \textbf{Terms} & \textbf{Selected} & $\Delta$ (pp) \\
        \midrule
            MSD & $76.34\pm1.64$ & $B+E+S+D$ & $81.73\pm1.43$ & $+5.38$ \\
            MNI & $70.72\pm2.15$ & $B+E+S+D$ & $75.65\pm1.55$ & $+4.94$ \\            
            ADNI & $77.32\pm1.95$ & $E+S+D$ & $80.85\pm2.05$ & $+3.53$ \\
            HFH & $69.06\pm0.32$ & $S+D$ & $73.01\pm2.17$ & $+3.95$ \\
        \bottomrule
    \end{tabular}
    \caption{MedSAM3 adaptation: final-update foreground Dice (\%) and paired gains after 200 updates on MSD and ADNI, 400 on MNI-HISUB25, and 125 on HFH. MNI-HISUB25 scores are averaged across three subfields. The selected objectives improve Dice in all nine matched runs on MSD, ADNI, and MNI-HISUB25, and eight of nine on HFH. Each partition contains 5 training crops for MSD, 2 for ADNI, and 10 for MNI-HISUB25 and HFH.}
    \label{tab:adapt}
\end{table}

\subsection{Spatial supervision for MedSAM3 adaptation}

MedSAM3 benchmarks exhibit good performance improvement across different settings. Generally, a smaller amount of annotated data is required to train these models, but we observed that a higher training time is required to reach comparable performance to models trained from scratch. 

\paragraph{MSD.}
{
All four constraints improve mean Dice from 76.34\% to 81.73\% (Table~\ref{tab:adapt}), with a mean paired gain of 5.38 percentage points across all nine matched runs. 
Partition-level gains range from 4.74 to 5.71 points.
The $B+E$ objective, evaluated in an earlier batch, achieves 80.12\% versus its batch-specific baseline of 74.93\% ($+5.19$ points).
Comparisons use matched baselines from the same batch (Appendix~\ref{app:adapt}).
}

\paragraph{MNI.}
{
After 400 updates, all four constraints increase mean subfield Dice from 70.72\% to 75.65\% ($+4.94$ paired points), improving all nine matched runs.
All three subfields benefit, particularly CA4/dentate gyrus (67.24\% to 73.74\%).
In contrast, $S$ alone reduces Dice to 69.91\%, 0.80 points below baseline.
}

\paragraph{ADNI.}
{
The $E+S+D$ objective increases mean Dice from 77.32\% to 80.85\% ($+3.53$ paired points), improving all nine matched runs, with partition-level gains of 3.36–3.77 points.
All four constraints achieve a similar Dice of 80.74\%.
}

\paragraph{HFH.}
{
After 125 updates, $S+D$ achieves the highest mean validation Dice, increasing it from 69.06\% to 73.01\% (+3.95 paired points), with improvements in eight of nine matched runs. 
False positive (FP) and false negative (FN) voxels decrease by 30.0\% and 1.8\%, respectively, suggesting that the constraints remain beneficial after medical pretraining.
}

\begin{figure}[t!]
    \centering
    \includegraphics[width=0.7\linewidth]{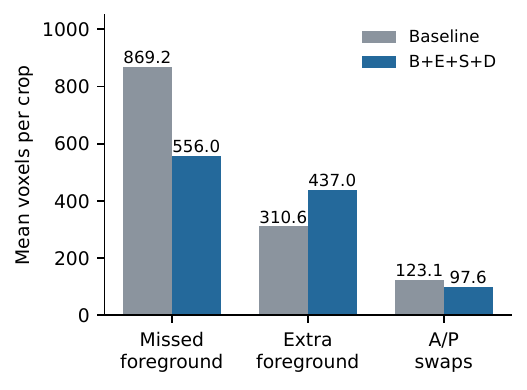}
    \caption{Voxel errors on MSD for MedSAM3 adapted with all four constraints versus the matched baseline, averaged across validation crops, seeds, and partitions. The constrained model reduces FNs and anterior–posterior label confusion but increases FPs.}
    \label{fig:errors}
\end{figure}

\subsection{Error analysis}
{
Higher Dice does not necessarily reduce all error types. We distinguish FN, FP, and foreground class swaps.
For MedSAM3 on MSD with all four constraints (Figure~\ref{fig:errors}), FN decrease from 869.18 to 555.99 voxels per crop ($-36.0\%$) and class swaps from 123.13 to 97.59 ($-20.7\%$), while FP increase from 310.63 to 436.97 ($+40.7\%$).
Thus, the model recovers more foreground tissue but also oversegments the background.
These relative changes have different denominators and are not directly comparable.
}
{Models trained from scratch exhibit different trade-offs: Swin UNETR on MSD reduces FP by 59.9\% but increases FN by 258.8\%, whereas nnU-Net on MNI reduces both FN (6.7\%) and FP (9.1\%).
Therefore, error patterns depend on the architecture and dataset.
Appendix~\ref{app:errors} provides complete results, while Appendix~\ref{app:qualitative} shows improved and worsened examples from separate reproduction runs; quantitative results refer exclusively to the original runs.
}
\section{Conclusion}
{
Our results show that geometric constraints derived directly from existing hippocampal annotations can improve segmentation under low-data and limited-compute conditions, without requiring additional manual annotations.
Improvements are observed across architectures trained from scratch and after medical pretraining, suggesting that geometry-based supervision can complement both conventional training and parameter-efficient adaptation.
However, no single combination consistently outperforms the others across datasets and architectures.
The benefits depend on the model, anatomical labels, and training configuration, and higher Dice scores can arise from different trade-offs between missed tissue, background oversegmentation, and foreground class confusion. By evaluating multiple objectives against matched baselines under fixed training budgets, and reporting unsuccessful combinations alongside improvements, we provide a more complete assessment of these effects. Our findings remark on the importance of implementing a solid experimental pipeline and showcase procedures for adapting geometric constraints to new datasets or models. Future work should disentangle spatial weighting from additional supervision, examine sensitivity to annotation availability and training duration, and evaluate generalization in independent datasets with expert readers, possibly in a real-world clinical setting. 
Further investigation of boundary accuracy, anatomical plausibility, and class-specific errors would help determine whether overlap improvements translate into more reliable hippocampal delineation.

\section*{LLM Usage Statement}
OpenAI ChatGPT and Codex assisted with literature organization, manuscript drafting, equation checks against project documentation, aggregating archived results, and preparing tables and figures.
The authors are responsible for verifying the final manuscript and its evidence.
{
    \small
    \bibliographystyle{ieeenat_fullname}
    \bibliography{main}

@article{liu2019recent,
  title={Recent progress in semantic image segmentation: X. Liu et al.},
  author={Liu, Xiaolong and Deng, Zhidong and Yang, Yuhan},
  journal={Artificial Intelligence Review},
  volume={52},
  number={2},
  pages={1089--1106},
  year={2019},
  publisher={Springer}
}

@inproceedings{jadon2020survey,
  title={A survey of loss functions for semantic segmentation},
  author={Jadon, Shruti},
  booktitle={2020 IEEE conference on computational intelligence in bioinformatics and computational biology (CIBCB)},
  pages={1--7},
  year={2020},
  organization={IEEE}
}

@article{mo2022review,
  title={Review the state-of-the-art technologies of semantic segmentation based on deep learning},
  author={Mo, Yujian and Wu, Yan and Yang, Xinneng and Liu, Feilin and Liao, Yujun},
  journal={Neurocomputing},
  volume={493},
  pages={626--646},
  year={2022},
  publisher={Elsevier}
}

@article{nogovitsyn2020canbind,
  author = {Nogovitsyn, Nikita and Muller, Meghan and Souza, Roberto and Hassel, Stefanie and Arnott, Stephen R. and Davis, Andrew D. and Hall, Geoffrey B. and Harris, Jacquelyn K. and Zamyadi, Mojdeh and Metzak, Paul D. and others},
  title = {Hippocampal Tail Volume as a Predictive Biomarker of Antidepressant Treatment Outcomes in Patients with Major Depressive Disorder: A {CAN-BIND} Report},
  journal = {Neuropsychopharmacology},
  volume = {45},
  number = {2},
  pages = {283--291},
  year = {2020},
  doi = {10.1038/s41386-019-0542-1}
}

@article{boccardi2015training,
  author = {Boccardi, Marina and Bocchetta, Martina and Morency, F{\'e}lix C. and Collins, D. Louis and Nishikawa, Masami and Ganzola, Rossana and Grothe, Michel J. and Wolf, Dominik and Redolfi, Alberto and Pievani, Michela and others},
  title = {Training Labels for Hippocampal Segmentation Based on the {EADC--ADNI} Harmonized Hippocampal Protocol},
  journal = {Alzheimer's \& Dementia},
  volume = {11},
  number = {2},
  pages = {175--183},
  year = {2015},
  doi = {10.1016/j.jalz.2014.12.002}
}

@inproceedings{bergamin2025integrating,
  author = {Bergamin, Luca and Dimitri, Giovanna Maria and Aiolli, Fabio},
  title = {Integrating Background Knowledge in Medical Semantic Segmentation with Logic Tensor Networks},
  booktitle = {International Joint Conference on Neural Networks},
  pages = {1--7},
  year = {2025},
  doi = {10.1109/IJCNN64981.2025.11227885}
}

@article{isensee2021nnunet,
  author = {Isensee, Fabian and Jaeger, Paul F. and Kohl, Simon A. A. and Petersen, Jens and Maier-Hein, Klaus H.},
  title = {{nnU-Net}: A Self-Configuring Method for Deep Learning-Based Biomedical Image Segmentation},
  journal = {Nature Methods},
  volume = {18},
  pages = {203--211},
  year = {2021},
  doi = {10.1038/s41592-020-01008-z}
}

@article{grilli2023kenn,
  author = {Grilli, Eleonora and Daniele, Alessandro and Bassier, Maarten and Remondino, Fabio and Serafini, Luciano},
  title = {Knowledge Enhanced Neural Networks for Point Cloud Semantic Segmentation},
  journal = {Remote Sensing},
  volume = {15},
  number = {10},
  pages = {2590},
  year = {2023},
  doi = {10.3390/rs15102590}
}

@inproceedings{hatamizadeh2022swin,
  author = {Hatamizadeh, Ali and Nath, Vishwesh and Tang, Yucheng and Yang, Dong and Roth, Holger R. and Xu, Daguang},
  title = {{Swin UNETR}: Swin Transformers for Semantic Segmentation of Brain Tumors in {MRI} Images},
  booktitle = {Brainlesion: Glioma, Multiple Sclerosis, Stroke and Traumatic Brain Injuries},
  pages = {272--284},
  year = {2022},
  doi = {10.1007/978-3-031-08999-2_22}
}

@article{kervadec2021boundary,
  author = {Kervadec, Hoel and Bouchtiba, Jihene and Desrosiers, Christian and Granger, Eric and Dolz, Jose and Ben Ayed, Ismail},
  title = {Boundary Loss for Highly Unbalanced Segmentation},
  journal = {Medical Image Analysis},
  volume = {67},
  pages = {101851},
  year = {2021},
  doi = {10.1016/j.media.2020.101851}
}

@article{antonelli2022msd,
  author = {Antonelli, Michela and Reinke, Annika and Bakas, Spyridon and Farahani, Keyvan and Kopp-Schneider, Annette and Landman, Bennett A. and Litjens, Geert and Menze, Bjoern and Ronneberger, Olaf and Summers, Ronald M. and others},
  title = {The Medical Segmentation Decathlon},
  journal = {Nature Communications},
  volume = {13},
  pages = {4128},
  year = {2022},
  doi = {10.1038/s41467-022-30695-9}
}

@article{badreddine2022ltn,
  author = {Badreddine, Samy and d'Avila Garcez, Artur and Serafini, Luciano and Spranger, Michael},
  title = {Logic Tensor Networks},
  journal = {Artificial Intelligence},
  volume = {303},
  pages = {103649},
  year = {2022},
  doi = {10.1016/j.artint.2021.103649}
}

@article{badreddine2023logltn,
  author = {Badreddine, Samy and Serafini, Luciano and Spranger, Michael},
  title = {{logLTN}: Differentiable Fuzzy Logic in the Logarithm Space},
  journal = {arXiv preprint arXiv:2306.14546},
  year = {2023}
}

@inproceedings{ronneberger2015unet,
  author = {Ronneberger, Olaf and Fischer, Philipp and Brox, Thomas},
  title = {{U-Net}: Convolutional Networks for Biomedical Image Segmentation},
  booktitle = {Medical Image Computing and Computer-Assisted Intervention},
  pages = {234--241},
  year = {2015},
  doi = {10.1007/978-3-319-24574-4_28}
}

@inproceedings{cicek2016unet,
  author = {{\c{C}}i{\c{c}}ek, {\"O}zg{\"u}n and Abdulkadir, Ahmed and Lienkamp, Soeren S. and Brox, Thomas and Ronneberger, Olaf},
  title = {{3D U-Net}: Learning Dense Volumetric Segmentation from Sparse Annotation},
  booktitle = {Medical Image Computing and Computer-Assisted Intervention},
  pages = {424--432},
  year = {2016},
  doi = {10.1007/978-3-319-46723-8_49}
}

@inproceedings{hatamizadeh2022unetr,
  author = {Hatamizadeh, Ali and Tang, Yucheng and Nath, Vishwesh and Yang, Dong and Myronenko, Andriy and Landman, Bennett and Roth, Holger R. and Xu, Daguang},
  title = {{UNETR}: Transformers for {3D} Medical Image Segmentation},
  booktitle = {IEEE/CVF Winter Conference on Applications of Computer Vision},
  pages = {574--584},
  year = {2022}
}

@article{liu2025medsam3,
  author = {Liu, Anglin and Cao, Xu R. and Shen, Yifan and Lu, Yi and Li, Xiang and Chen, Qianqian and Chen, Jintai},
  title = {{MedSAM3}: Delving into Segment Anything with Medical Concepts},
  journal = {arXiv preprint arXiv:2511.19046},
  year = {2025}
}

@misc{hu2021lora,
  author = {Hu, Edward J. and Shen, Yelong and Wallis, Phillip and Allen-Zhu, Zeyuan and Li, Yuanzhi and Wang, Shean and Wang, Lu and Chen, Weizhu},
  title = {{LoRA}: Low-Rank Adaptation of Large Language Models},
  year = {2021}, eprint = {2106.09685}, eprinttype = {arxiv},
  url = {https://arxiv.org/abs/2106.09685}
}

@misc{harpReleasedLabels,
  author = {{EADC--ADNI Harmonized Protocol}},
  title = {Released Images: Final Release},
  year = {n.d.},
  url = {https://www.hippocampal-protocol.net/SOPs/labels.php},
  urldate = {2026-10-11}
}

@article{kulaga2015subfields,
  author = {Kulaga-Yoskovitz, Jessie and Bernhardt, Boris C. and Hong, Seok-Jun and Mansi, Tommaso and Liang, Kevin E. and van der Kouwe, Andre J. W. and Smallwood, Jonathan and Bernasconi, Andrea and Bernasconi, Neda},
  title = {Multi-contrast submillimetric 3 Tesla hippocampal subfield segmentation protocol and dataset},
  journal = {Scientific Data},
  volume = {2}, pages = {150059}, year = {2015},
  doi = {10.1038/sdata.2015.59}
}

@article{risacher2010longitudinal,
 author = {Risacher, Shannon L. and Shen, Li and West, John D. and Kim, Sungeun and McDonald, Brenna C. and Beckett, Laurel A. and Harvey, Danielle J. and Jack, Clifford R. and Weiner, Michael W. and Saykin, Andrew J. and {Alzheimer's Disease Neuroimaging Initiative}},
 title = {Longitudinal {MRI} Atrophy Biomarkers: Relationship to Conversion in the {ADNI} Cohort},
 journal = {Neurobiology of Aging}, year = {2010}, volume = {31}, number = {8}, pages = {1401--1418},
 doi = {10.1016/j.neurobiolaging.2010.04.029}
}

@incollection{shapley1953value,
 author = {Shapley, Lloyd S.}, title = {A Value for n-Person Games},
 booktitle = {Contributions to the Theory of Games, Volume II},
 editor = {Kuhn, Harold William and Tucker, Albert William},
 publisher = {Princeton University Press}, year = {1953}, pages = {307--318},
 doi = {10.1515/9781400881970-018}
}

@article{rahnemoonfar2021floodnet,
 author = {Rahnemoonfar, Maryam and Chowdhury, Tashnim and Sarkar, Argho and Varshney, Debvrat and Yari, Masoud and Murphy, Robin R.},
 title = {{FloodNet}: A High Resolution Aerial Imagery Dataset for Post Flood Scene Understanding},
 journal = {IEEE Access}, volume = {9}, pages = {89644--89654}, year = {2021},
 doi = {10.1109/ACCESS.2021.3090981}
}

@inproceedings{karani2018lifelong,
 author = {Karani, Neerav and Chaitanya, Krishna and Baumgartner, Christian and Konukoglu, Ender},
 title = {A Lifelong Learning Approach to Brain {MR} Segmentation Across Scanners and Protocols},
 booktitle = {Medical Image Computing and Computer Assisted Intervention},
 year = {2018}, url = {https://arxiv.org/abs/1805.10170}
}

@inproceedings{donadello2017semantic,
  author    = {Donadello, Ivan and Serafini, Luciano and d'Avila Garcez, Artur},
  title     = {Logic Tensor Networks for Semantic Image Interpretation},
  booktitle = {Proceedings of the Twenty-Sixth International Joint Conference
               on Artificial Intelligence (IJCAI)},
  year      = {2017},
  pages     = {1596--1602},
  doi       = {10.24963/ijcai.2017/221}
}

@article{jafari2011hippocampal,
  author  = {Jafari-Khouzani, Kourosh and Elisevich, Kost and Patel, Suresh and Soltanian-Zadeh, Hamid},
  title   = {Dataset of magnetic resonance images of nonepileptic subjects and temporal lobe epilepsy patients for validation of hippocampal segmentation techniques},
  journal = {Neuroinformatics},
  year    = {2011},
  volume  = {9},
  number  = {4},
  pages   = {335--346},
  doi     = {10.1007/s12021-010-9096-4}
}

@article{haralick1987morphology,
  author = {Haralick, Robert M. and Sternberg, Stanley R. and Zhuang, Xinhua},
  title = {Image Analysis Using Mathematical Morphology},
  journal = {IEEE Transactions on Pattern Analysis and Machine Intelligence},
  volume = {9}, number = {4}, pages = {532--550}, year = {1987},
  doi = {10.1109/TPAMI.1987.4767941}
}

@article{karimi2020hausdorff,
  author = {Karimi, Davood and Salcudean, Septimiu E.},
  title = {Reducing the {Hausdorff} Distance in Medical Image Segmentation with Convolutional Neural Networks},
  journal = {IEEE Transactions on Medical Imaging},
  volume = {39}, number = {2}, pages = {499--513}, year = {2020},
  doi = {10.1109/TMI.2019.2930068}
}

@inproceedings{xu2018semantic,
  author = {Xu, Jingyi and Zhang, Zilu and Friedman, Tal and Liang, Yitao and Van den Broeck, Guy},
  title = {A Semantic Loss Function for Deep Learning with Symbolic Knowledge},
  booktitle = {Proceedings of the 35th International Conference on Machine Learning},
  pages = {5502--5511}, year = {2018}
}

@article{pipitone2014multiatlas,
  author = {Pipitone, Jon and Park, Min Tae M. and Winterburn, Julie and Lett, Tristram A. and Lerch, Jason P. and Pruessner, Jens C. and Lepage, Martin and Voineskos, Aristotle N. and Chakravarty, M. Mallar and {Alzheimer's Disease Neuroimaging Initiative}},
  title = {Multi-atlas Segmentation of the Whole Hippocampus and Subfields Using Multiple Automatically Generated Templates},
  journal = {NeuroImage}, volume = {101}, pages = {494--512}, year = {2014},
  doi = {10.1016/j.neuroimage.2014.04.054}
}

@inproceedings{esser2021taming,
  author    = {Esser, Patrick and Rombach, Robin and Ommer, Bj{\"o}rn},
  title     = {Taming Transformers for High-Resolution Image Synthesis},
  booktitle = {Proceedings of the IEEE/CVF Conference on Computer Vision
               and Pattern Recognition},
  pages     = {12873--12883},
  year      = {2021}
}

@phdthesis{marsden2019crowd,
  author = {Marsden, Mark},
  title  = {Crowd Behaviour and Congestion Analysis Through Deep Machine Learning},
  school = {Dublin City University},
  year   = {2019},
  url    = {https://doras.dcu.ie/22860/}
}

@inproceedings{pascanu2013difficulty,
  author    = {Pascanu, Razvan and Mikolov, Tomas and Bengio, Yoshua},
  title     = {On the Difficulty of Training Recurrent Neural Networks},
  booktitle = {Proceedings of the 30th International Conference on Machine Learning},
  series    = {Proceedings of Machine Learning Research},
  volume    = {28},
  pages     = {1310--1318},
  year      = {2013}
}

@article{cotter2019optimization,
  author  = {Cotter, Andrew and Jiang, Heinrich and Gupta, Maya and Wang, Serena
             and Narayan, Taman and You, Seungil and Sridharan, Karthik},
  title   = {Optimization with Non-Differentiable Constraints with Applications
             to Fairness, Recall, Churn, and Other Goals},
  journal = {Journal of Machine Learning Research},
  volume  = {20},
  number  = {172},
  pages   = {1--59},
  year    = {2019}
}

@inproceedings{zhou2023narrowband,
  author = {Zhou, Zhechen and Cai, Lang and Yin, Pengfei and Qian, Xusheng and Dai, Yakang and Zhou, Zhiyong},
  title = {Narrow-band loss - a novel loss function focused on target boundary},
  booktitle = {2023 45th Annual International Conference of the IEEE Engineering in Medicine and Biology Society (EMBC)},
  pages = {1--4},
  year = {2023},
  doi = {10.1109/EMBC40787.2023.10340038}
}
}
\onecolumn
\appendix
{\centering\Large\textbf{\thetitle}\\
\vspace{0.5em}Supplementary Material\par\vspace{1em}}
\raggedbottom
\makeatletter
\renewenvironment{table*}[1][]{%
  \par\addvspace{10pt}\noindent\begin{minipage}{\textwidth}\captionsetup{type=table}%
}{\end{minipage}\par\addvspace{10pt}}
\renewenvironment{figure*}[1][]{%
  \par\addvspace{10pt}\noindent\begin{minipage}{\textwidth}\captionsetup{type=figure}%
}{\end{minipage}\par\addvspace{10pt}}
\makeatother
\begingroup
\makeatletter
\renewcommand\paragraph{\@startsection{paragraph}{4}{\z@}{1ex plus .5ex minus .2ex}{-1em}{\normalfont\normalsize\bfseries}}
\makeatother
\setlength{\abovedisplayskip}{6pt}
\setlength{\belowdisplayskip}{6pt}
\renewcommand{\arraystretch}{0.90}
\captionsetup[table]{skip=4pt}
\renewenvironment{table*}[1][]{%
  \par\addvspace{4pt}\noindent\begin{minipage}{\textwidth}\captionsetup{type=table}%
}{\end{minipage}\par\addvspace{4pt}}
\section{Experimental Protocol and Interpretation}

\label{app:protocol}
\paragraph{Replication units.}
For each condition, we used three data partitions and repeated training with three optimization seeds per partition, for nine runs in total. Within each partition, all three runs used the same training and validation crops. These repetitions measure optimization variation within each split
and variation across the three selected partitions.

\paragraph{MNI run provenance.}
The MNI comparison for models trained from scratch contains 504 unique model--objective--partition--seed runs. Of these, 97 had already been completed under settings matching the final protocols and were incorporated once from verified archives; the remaining 407 were completed in the final execution stage.

\paragraph{Objective inventory.}
We evaluate fourteen combinations of four auxiliary terms: boundary-band membership (\(B\)), edge consistency (\(E\)), classwise signed distance (\(S\)), and depth-weighted class supervision (\(D\)), including the baseline with no auxiliary terms. These cover all possible combinations except \(E\) alone and \(E+S\), which showed no consistent validation Dice gain over the baseline and \(S\) alone, respectively, in exploratory comparisons. Every combination retains the model-specific supervised segmentation loss.

\paragraph{Baseline objectives and preprocessing.}
Each constrained run retains the supervised segmentation loss of its matched baseline. The baseline losses vary across architectures.
MSD/ADNI conventional images are z-score normalized over non--zero
intensities and padded/centrally cropped to $64^3$ without resizing
anatomy. Label geometry is retained
on the processed grids. MNI-HISUB25 crops of $40\times56\times48$ voxels are z-score normalized over nonzero intensities and symmetrically padded to $64^3$, without resizing anatomy. HFH uses $64\times32\times64$ crops resampled to $1\times2\times1$ mm spacing; for models trained from scratch, these crops are z-score normalized over nonzero intensities and symmetrically padded to $64^3$.

\paragraph{Calibration.}
For models trained from scratch, let $\nabla^{(i)}$ denote differentiation
with respect to the detached float32 primary logits for training case $i$.
We write $\nabla^{(i)}\mathcal L_{\rm seg}$ for the baseline gradient and
$\nabla^{(i)}\mathcal L_j$ for the gradient of auxiliary term $j$.
These gradients determine the calibrated weight $\lambda_j$.
The activation factor $g_j(t)$ specifies the fraction of the weight
applied at update $t$.
Let $K_j$ contain the selected terms preceding $j$ in the order
$B\rightarrow E\rightarrow S\rightarrow D$. The accumulated gradient
and the gradient ratio used for calibration are
\begin{align}
\nabla^{(i)}\mathcal L_{<j}&=\nabla^{(i)}\mathcal L_{\rm seg}
 +\sum_{k\in K_j}\lambda_k\nabla^{(i)}\mathcal L_k,\\
r_{j}^{(i)}&=\frac{\operatorname{RMS}(\nabla^{(i)}\mathcal L_j)}
 {\operatorname{RMS}(\nabla^{(i)}\mathcal L_{<j})},\\
\lambda_j&=\min\left\{\frac{\eta}{\operatorname{median}_i r^{(i)}_{j}},
\frac{\kappa}{Q_{.95}(\{r^{(i)}_{j}\})}\right\}.
\end{align}
Here $\eta$ is the target median of the weighted gradient ratios $\lambda_j r_j^{(i)}$, and $\kappa$ caps their 95th percentile.
The coefficient $\lambda_j$ sets the full weight of term $j$. We estimate it from gradient magnitudes on training examples and hold it fixed thereafter. For each architecture--dataset pair, preliminary runs determine a validation-Dice threshold for activation. The term remains inactive until validation Dice exceeds this threshold; a linear ramp then introduces its calibrated weight over the $R_j$ optimizer updates, chosen during preliminary runs . On the first active update, $g_j(t)=1/R_j$. It increases by $1/R_j$ on each subsequent update until it reaches 1. Ratios must be finite and positive. The percentile cap can prevent the median ratio from reaching its target. Each combination receives its own coefficients, fixed after calibration.

\paragraph{MedSAM3 adaptation.} Across MSD, MNI-HISUB25, ADNI, and HFH, the adaptation experiments use a frozen backbone and trainable low-rank adapters. Spatial supervision is derived from the training masks, and the class prompts are fixed for evaluation.

\paragraph{Compute accounting.}
The optimization ceiling controls the computation charged to training updates, including active auxiliary losses. Table~\ref{tab:resources} reports observed update counts and training and calibration costs for the selected objectives on MSD, MNI-HISUB25, ADNI, and HFH. Calibration is accounted for separately; target preparation, validation, data loading, and storage lie outside the optimization ceiling.
\begin{table*}[t]
\centering\small
\setlength{\tabcolsep}{4pt}
\begin{tabular}{@{}llrrrr@{}}
\toprule
\textbf{Data} & \textbf{Model} & \textbf{Base updates} & \textbf{Selected updates} & \textbf{Train GFLOPs} & \textbf{Calibration GFLOPs} \\
\midrule
MSD & nnU-Net & 90--90 & 89--89 & 31,627.8 & 1,188.2 \\
MSD & SwinUNETR & 206--206 & 206--206 & 31,956.8 & 524.5 \\
MSD & UNETR & 245--245 & 245--245 & 31,894.4 & 433.3 \\
MSD & 3D U-Net & 563--563 & 562--562 & 31,957.6 & 193.4 \\
MNI & nnU-Net & 150--150 & 149--149 & 52,971.1 & 2,377.2 \\
MNI & SwinUNETR & 343--343 & 343--343 & 53,235.2 & 1,045.9 \\
MNI & UNETR & 409--409 & 409--409 & 53,261.0 & 867.8 \\
MNI & 3D U-Net & 939--939 & 937--937 & 53,260.6 & 384.9 \\
ADNI & nnU-Net & 90--90 & 90--90 & 31,976.2 & 1,187.7 \\
ADNI & SwinUNETR & 206--206 & 206--206 & 31,946.4 & 523.8 \\
ADNI & UNETR & 245--245 & 245--245 & 31,886.6 & 435.0 \\
ADNI & 3D U-Net & 563--563 & 562--562 & 31,938.1 & 193.1 \\
HFH & nnU-Net & 90--90 & 87--87 & 31,730.9 & 1,189.0 \\
HFH & SwinUNETR & 206--206 & 206--206 & 31,939.8 & 525.2 \\
HFH & UNETR & 245--245 & 245--245 & 31,872.4 & 434.8 \\
HFH & 3D U-Net & 563--563 & 563--563 & 31,961.5 & 195.8 \\
\bottomrule
\end{tabular}
\caption{Observed update ranges for baseline and selected objectives; training and calibration costs are means across the nine runs of each selected objective. }
\label{tab:resources}
\end{table*}

\endgroup

\section{Complete Results: Training from Scratch}
\label{app:full}
This section examines how the effect of spatial supervision varies across objectives, architectures, and datasets. Tables~\ref{tab:msd-full}--\ref{tab:hfh-full} report all fourteen combinations for each of the four architectures, using three partitions and three optimization seeds per partition. They show both the magnitude and variability of the changes relative to each model's baseline. Figure~\ref{fig:scratch} compares baseline and selected-objective Dice, while Figure~\ref{fig:ablation} summarizes the complete pattern of improvements and decreases. Highlighted entries identify the highest mean validation Dice within each dataset--architecture comparison.
\begin{figure*}[t]
\centering
\includegraphics[width=.98\textwidth]{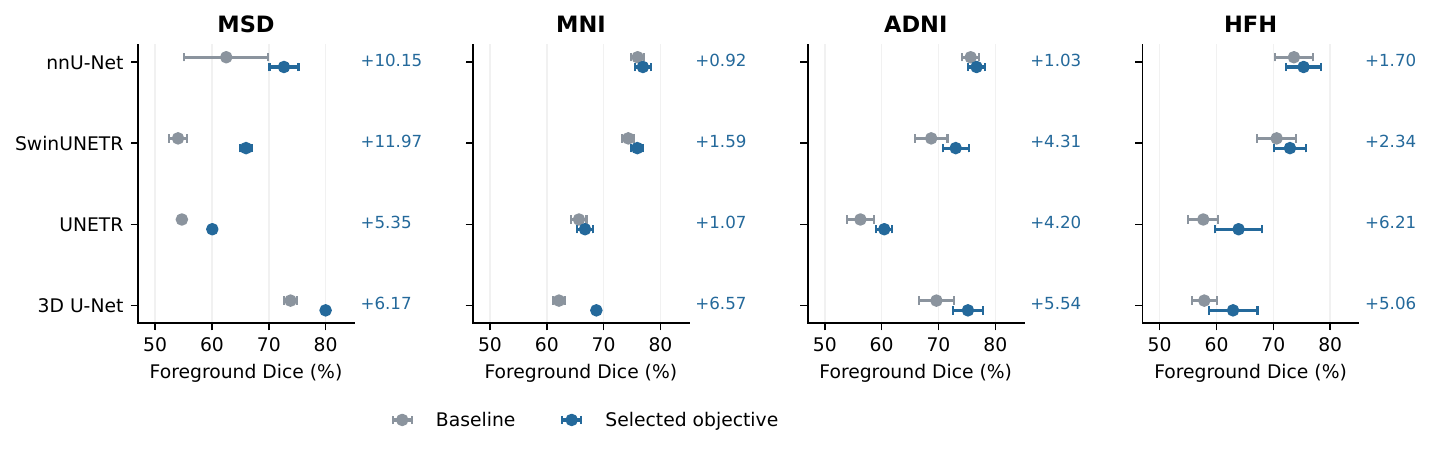}
\caption{Absolute foreground Dice and paired gains for the same
selected objectives as Table~\ref{tab:scratch}. Gray plots: baseline; blue plots:
selected objective. Whiskers are standard deviation across 3 seeds-averaged folds.
Numbers reported in blue are gains in percentage
points. Larger gains need not imply a higher final score. Dataset
panels use different label tasks and MNI has a larger budget.}
\label{fig:scratch}
\end{figure*}
\newpage
\begingroup
\renewcommand{\arraystretch}{0.90}
\captionsetup[table]{skip=4pt}
\renewenvironment{table*}[1][]{%
  \par\addvspace{4pt}\noindent\begin{minipage}{\textwidth}\captionsetup{type=table}%
}{\end{minipage}\par\addvspace{4pt}}
\begin{table*}[t]
\centering\small
\setlength{\tabcolsep}{4pt}
\begin{tabular}{@{}lrrrr@{}}
\toprule
\textbf{Added terms} & \textbf{nnU-Net} & \textbf{SwinUNETR} & \textbf{UNETR} & \textbf{3D U-Net} \\
\midrule
Baseline & $62.52\pm7.37$ & $54.04\pm1.53$ & $54.71\pm0.50$ & $73.83\pm1.08$ \\
$+B$ & $70.07\pm3.13$ & $57.89\pm1.28$ & $58.60\pm0.91$ & $78.66\pm1.07$ \\
$+S$ & $60.48\pm7.98$ & $54.30\pm1.38$ & $55.49\pm0.11$ & $73.66\pm1.54$ \\
$+B+S$ & $70.12\pm3.23$ & $59.01\pm1.58$ & $59.86\pm0.70$ & $78.68\pm0.86$ \\
$+B+E$ & $68.97\pm3.76$ & $58.03\pm1.31$ & $58.85\pm0.83$ & $79.54\pm0.78$ \\
$+B+E+S$ & $69.00\pm3.83$ & $59.20\pm1.52$ & $\mathbf{60.07\pm0.33}$ & $79.36\pm0.64$ \\
$+D$ & $64.13\pm6.50$ & $62.28\pm1.29$ & $56.47\pm1.12$ & $76.13\pm1.18$ \\
$+B+D$ & $71.90\pm2.63$ & $65.07\pm1.05$ & $58.42\pm1.31$ & $78.85\pm0.70$ \\
$+E+D$ & $62.98\pm7.27$ & $63.00\pm1.37$ & $56.92\pm0.96$ & $77.02\pm1.05$ \\
$+S+D$ & $65.52\pm6.04$ & $62.48\pm1.39$ & $57.08\pm0.77$ & $76.19\pm0.91$ \\
$+B+E+D$ & $71.61\pm2.99$ & $65.59\pm0.98$ & $58.52\pm1.14$ & $\mathbf{80.00\pm0.64}$ \\
$+B+S+D$ & $\mathbf{72.67\pm2.55}$ & $65.70\pm0.96$ & $59.41\pm0.98$ & $78.78\pm1.15$ \\
$+E+S+D$ & $64.91\pm6.68$ & $63.16\pm1.19$ & $57.42\pm0.83$ & $77.16\pm1.32$ \\
$+B+E+S+D$ & $72.50\pm2.89$ & $\mathbf{66.00\pm1.02}$ & $59.60\pm0.89$ & $79.89\pm0.87$ \\
\bottomrule
\end{tabular}
\caption{MSD complete final-budget objective comparison. Foreground Dice (\%) is averaged over seeds within folds, then equally over folds; $\pm$ is sample SD across the three fold means, not a confidence interval. Each cell represents nine runs. Results reported in bold are the highest observed mean per model.}
\label{tab:msd-full}
\end{table*}

\begin{table*}[t]
\centering\small
\setlength{\tabcolsep}{4pt}
\begin{tabular}{@{}lrrrr@{}}
\toprule
\textbf{Added terms} & \textbf{nnU-Net} & \textbf{SwinUNETR} & \textbf{UNETR} & \textbf{3D U-Net} \\
\midrule
Baseline & $75.98\pm1.10$ & $74.33\pm1.07$ & $65.66\pm1.33$ & $62.14\pm1.06$ \\
$+B$ & $76.49\pm1.21$ & $75.73\pm0.96$ & $66.42\pm1.34$ & $67.36\pm0.29$ \\
$+S$ & $75.95\pm1.15$ & $74.31\pm1.08$ & $65.66\pm1.33$ & $62.09\pm1.54$ \\
$+B+S$ & $76.44\pm1.15$ & $75.51\pm0.92$ & $66.45\pm1.34$ & $67.09\pm0.61$ \\
$+B+E$ & $76.41\pm1.10$ & $75.91\pm1.02$ & $66.46\pm1.33$ & $67.99\pm0.61$ \\
$+B+E+S$ & $76.42\pm1.13$ & $75.74\pm0.96$ & $66.49\pm1.32$ & $68.11\pm0.80$ \\
$+D$ & $76.61\pm1.10$ & $74.64\pm1.08$ & $66.04\pm1.44$ & $65.89\pm1.43$ \\
$+B+D$ & $76.84\pm1.19$ & $75.75\pm1.00$ & $66.58\pm1.35$ & $67.74\pm0.14$ \\
$+E+D$ & $76.65\pm1.13$ & $75.14\pm1.10$ & $66.18\pm1.33$ & $66.74\pm1.48$ \\
$+S+D$ & $76.80\pm1.07$ & $74.64\pm1.07$ & $66.01\pm1.42$ & $66.21\pm1.40$ \\
$+B+E+D$ & $76.80\pm1.30$ & $\mathbf{75.92\pm1.05}$ & $\mathbf{66.73\pm1.35}$ & $68.52\pm0.37$ \\
$+B+S+D$ & $76.83\pm1.17$ & $75.62\pm0.89$ & $66.58\pm1.43$ & $68.00\pm0.36$ \\
$+E+S+D$ & $76.76\pm1.14$ & $75.06\pm1.14$ & $66.20\pm1.43$ & $66.93\pm1.32$ \\
$+B+E+S+D$ & $\mathbf{76.90\pm1.38}$ & $75.76\pm0.97$ & $66.71\pm1.44$ & $\mathbf{68.72\pm0.55}$ \\
\bottomrule
\end{tabular}
\caption{MNI complete final-budget objective comparison. Foreground Dice (\%) is averaged over seeds within folds, then equally over folds; $\pm$ is sample SD across the three fold means, not a confidence interval. Each cell represents nine runs. Bold marks the highest observed mean per model.}
\label{tab:mni-full}
\end{table*}

\begin{table*}[t]
\centering\small
\setlength{\tabcolsep}{4pt}
\begin{tabular}{@{}lrrrr@{}}
\toprule
\textbf{Added terms} & \textbf{nnU-Net} & \textbf{SwinUNETR} & \textbf{UNETR} & \textbf{3D U-Net} \\
\midrule
Baseline & $75.66\pm1.49$ & $68.72\pm2.86$ & $56.27\pm2.41$ & $69.64\pm3.13$ \\
$+B$ & $76.39\pm1.61$ & $72.06\pm2.42$ & $59.26\pm1.89$ & $73.45\pm2.32$ \\
$+S$ & $75.67\pm1.47$ & $68.65\pm2.66$ & $55.92\pm2.27$ & $69.40\pm3.18$ \\
$+B+S$ & $76.40\pm1.62$ & $71.99\pm2.56$ & $59.51\pm1.82$ & $74.31\pm2.55$ \\
$+B+E$ & $76.25\pm1.65$ & $72.40\pm2.34$ & $59.76\pm1.95$ & $74.21\pm3.87$ \\
$+B+E+S$ & $76.26\pm1.68$ & $72.34\pm2.51$ & $60.18\pm1.86$ & $74.40\pm3.55$ \\
$+D$ & $75.97\pm1.53$ & $70.07\pm2.56$ & $57.77\pm1.96$ & $71.61\pm2.38$ \\
$+B+D$ & $76.62\pm1.52$ & $72.63\pm2.34$ & $59.97\pm1.78$ & $74.15\pm2.91$ \\
$+E+D$ & $76.14\pm1.46$ & $70.50\pm2.66$ & $58.12\pm2.24$ & $71.93\pm2.76$ \\
$+S+D$ & $76.09\pm1.49$ & $70.03\pm2.66$ & $57.79\pm1.87$ & $71.62\pm2.38$ \\
$+B+E+D$ & $76.53\pm1.58$ & $\mathbf{73.03\pm2.27}$ & $60.36\pm1.59$ & $\mathbf{75.18\pm2.64}$ \\
$+B+S+D$ & $\mathbf{76.69\pm1.44}$ & $72.52\pm2.40$ & $59.79\pm1.86$ & $74.36\pm3.08$ \\
$+E+S+D$ & $76.19\pm1.55$ & $70.48\pm2.66$ & $58.34\pm2.20$ & $72.39\pm3.12$ \\
$+B+E+S+D$ & $76.54\pm1.48$ & $72.94\pm2.40$ & $\mathbf{60.46\pm1.43}$ & $75.02\pm2.99$ \\
\bottomrule
\end{tabular}
\caption{ADNI complete final-budget objective comparison. Foreground Dice (\%) is averaged over seeds within folds, then equally over folds; $\pm$ is sample SD across the three fold means, not a confidence interval. Each cell represents nine runs. Bold marks the highest observed mean per model.}
\label{tab:adni-full}
\end{table*}

\endgroup
\newpage

\begin{table*}[t]
\centering\small
\setlength{\tabcolsep}{4pt}
\begin{tabular}{@{}lrrrr@{}}
\toprule
\textbf{Added terms} & \textbf{nnU-Net} & \textbf{SwinUNETR} & \textbf{UNETR} & \textbf{3D U-Net} \\
\midrule
Baseline & $73.62\pm3.30$ & $70.58\pm3.43$ & $57.67\pm2.65$ & $57.85\pm2.16$ \\
$+B$ & $74.59\pm3.48$ & $72.77\pm3.22$ & $61.72\pm3.48$ & $62.90\pm4.30$ \\
$+S$ & $74.17\pm2.81$ & $70.56\pm3.42$ & $57.63\pm2.63$ & $57.71\pm2.15$ \\
$+B+S$ & $75.16\pm2.41$ & $72.77\pm3.22$ & $63.69\pm3.96$ & $62.79\pm4.19$ \\
$+B+E$ & $74.75\pm2.92$ & $72.75\pm3.29$ & $63.65\pm3.90$ & $62.90\pm4.26$ \\
$+B+E+S$ & $74.44\pm2.96$ & $72.75\pm3.29$ & $63.72\pm4.03$ & $62.89\pm4.26$ \\
$+D$ & $75.15\pm2.30$ & $71.32\pm3.28$ & $62.68\pm3.87$ & $62.02\pm3.50$ \\
$+B+D$ & $74.84\pm1.75$ & $72.92\pm2.74$ & $\mathbf{63.88\pm4.15}$ & $62.90\pm4.26$ \\
$+E+D$ & $\mathbf{75.32\pm3.08}$ & $71.09\pm3.48$ & $62.68\pm3.73$ & $61.87\pm3.41$ \\
$+S+D$ & $74.88\pm3.29$ & $71.30\pm3.06$ & $61.99\pm3.34$ & $61.31\pm3.20$ \\
$+B+E+D$ & $74.20\pm3.28$ & $72.90\pm3.13$ & $63.65\pm4.05$ & $\mathbf{62.91\pm4.30}$ \\
$+B+S+D$ & $74.23\pm3.24$ & $\mathbf{72.92\pm2.75}$ & $63.86\pm4.06$ & $62.89\pm4.14$ \\
$+E+S+D$ & $74.51\pm2.80$ & $71.10\pm3.28$ & $62.18\pm3.66$ & $61.28\pm3.23$ \\
$+B+E+S+D$ & $74.34\pm2.58$ & $71.93\pm2.83$ & $63.86\pm4.11$ & $62.89\pm4.25$ \\
\bottomrule
\end{tabular}
\caption{HFH final-budget foreground Dice (\%) for all fourteen combinations. Each cell gives the mean and sample standard deviation across three seed-averaged partitions. Bold marks the highest observed mean per model.}
\label{tab:hfh-full}
\end{table*}

\begin{figure*}[t]
\centering
\includegraphics[width=.96\textwidth]{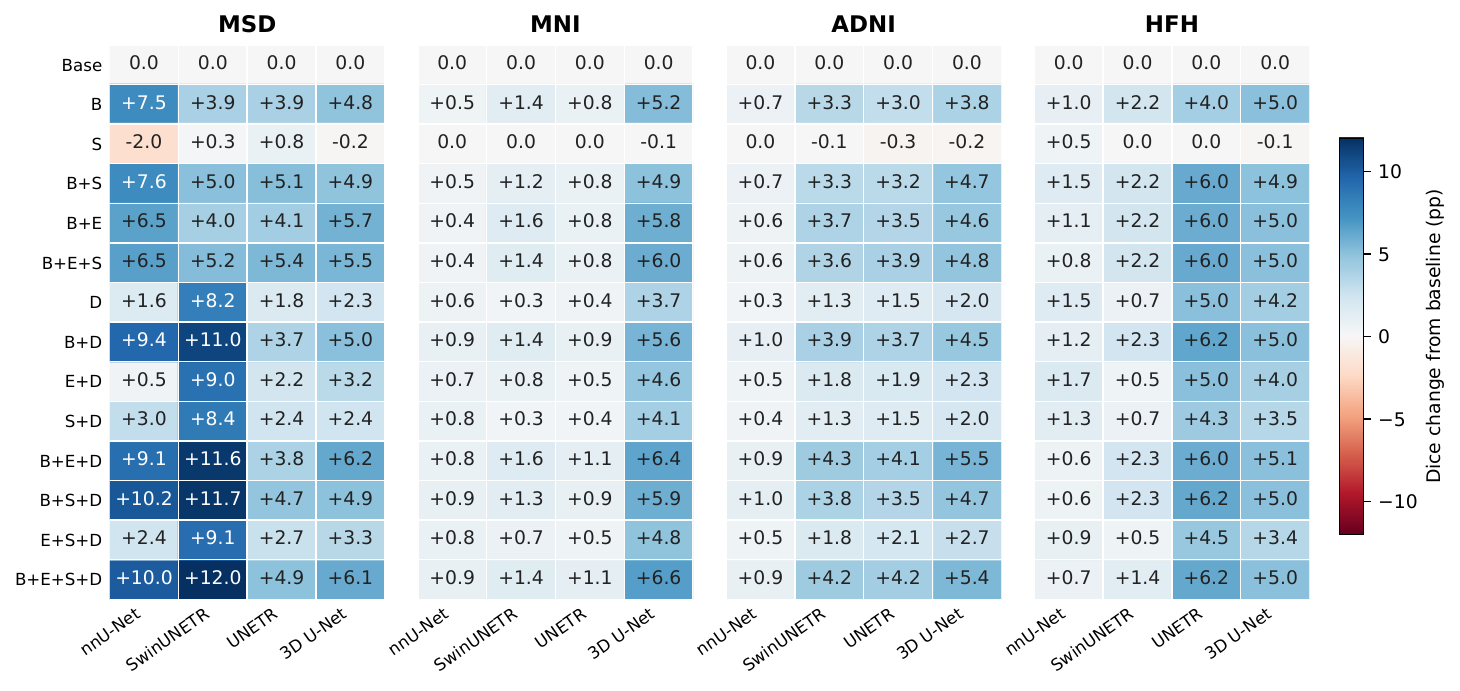}
\caption{Complete conventional-model ablation. Cells show mean Dice
change in percentage points from the matching baseline; blue indicates
improvement and orange/red indicates deterioration. Every cell uses
three partitions and three seeds. Full
scores and fold SDs appear in Tables~\ref{tab:msd-full},
\ref{tab:mni-full}, \ref{tab:adni-full}, and \ref{tab:hfh-full}.}
\label{fig:ablation}
\end{figure*}

\newpage
\noindent\begin{minipage}{\textwidth}
\section{Conditional Constraint Attribution}
\label{app:attribution}
\paragraph{Purpose of the analysis.}
Boundary-band supervision alone improved mean Dice across all evaluated dataset--architecture pairs trained from scratch. We therefore ask whether the remaining constraints could provide complementary supervision once boundary errors are explicitly targeted. A comparison such as $B+D$ versus $B$ measures the benefit of depth weighting in one setting; its benefit may differ when edge or signed-distance supervision is also present. We use conditional Shapley contributions to average these incremental changes over all possible orders of adding $E$, $S$, and $D$, keeping $B$ present throughout.
\paragraph{Computation}
The conventional-model inventory contains all eight combinations with
$B$ present. This allows an exact three-player Shapley
allocation~\cite{shapley1953value} for $T=\{E,S,D\}$ conditional on $B$.
Let $A\subseteq T$ denote the constraints added alongside $B$. For example, $A=\{E,D\}$ corresponds to training with $B+E+D$, while $A=\varnothing$ means using $B$ alone. We write $v_{f,s}(A)$ for the resulting validation Dice on fold $f$ and seed $s$, retaining that combination's archived \textit{recipe}.
The contribution of constraint $j$ is a weighted average of the Dice changes obtained by adding $j$ to combinations that do not already contain it. We denote this conditional Shapley contribution by $\phi_{j,f,s}^{\mid B}$:
\begin{equation}
\phi_{j,f,s}^{\mid B}=\sum_{A\subseteq T\setminus\{j\}}
\frac{|A|!(2-|A|)!}{3!}
\big[v_{f,s}(A\cup\{j\})-v_{f,s}(A)\big].
\end{equation}
We compute these contributions within each matched fold/seed cell,
average seeds within folds, and report the mean and sample SD across
three folds. Each allocation satisfies
$\sum_j\phi_{j,f,s}^{\mid B}=v_{f,s}(T)-v_{f,s}(\varnothing)$;
permutation and subset calculations agree for all 144 matched dataset/architecture/partition/seed combinations.
Table~\ref{tab:conditional-shapley} therefore allocates the gain of
$B+E+S+D$ relative to $B$ alone.
\paragraph{Interpretation and scope.}
Table~\ref{tab:conditional-shapley} shows that additional spatial supervision can complement boundary bands, but its contribution depends on the dataset and architecture. On MSD, Swin UNETR gains 8.11 percentage points from the full combination relative to $B$ alone, with depth weighting receiving 7.04 points of this allocation. On HFH, the same architecture instead loses 0.84 points, with negative conditional contributions from all three additional terms. Thus, the analysis distinguishes settings where combining constraints adds useful supervision from those where boundary bands alone perform better.

These contributions describe additions to $B$; they do not measure the contribution of $B$ itself or establish a ranking across combinations without it. Because each combination retains its calibrated weights and activation schedule, the attribution applies to the tested training recipes.
\begin{table*}[t]
\centering\small
\begin{tabular}{@{}llrrrr@{}}
\toprule
\textbf{Data} & \textbf{Model} & $E\mid B$ & $S\mid B$ & $D\mid B$ & $BESD-B$ (pp) \\
\midrule
MSD & nnU-Net & $-0.66\pm0.48$ & $+0.44\pm0.00$ & $+2.64\pm0.72$ & $+2.43$ \\
MSD & SwinUNETR & $+0.27\pm0.12$ & $+0.81\pm0.11$ & $+7.04\pm0.67$ & $+8.11$ \\
MSD & UNETR & $+0.20\pm0.16$ & $+1.15\pm0.54$ & $-0.35\pm0.76$ & $+1.00$ \\
MSD & 3D U-Net & $+0.97\pm0.24$ & $-0.07\pm0.12$ & $+0.33\pm0.08$ & $+1.23$ \\
MNI & nnU-Net & $-0.01\pm0.05$ & $+0.02\pm0.09$ & $+0.41\pm0.12$ & $+0.41$ \\
MNI & SwinUNETR & $+0.18\pm0.06$ & $-0.18\pm0.11$ & $+0.03\pm0.02$ & $+0.03$ \\
MNI & UNETR & $+0.09\pm0.07$ & $+0.01\pm0.04$ & $+0.19\pm0.08$ & $+0.29$ \\
MNI & 3D U-Net & $+0.75\pm0.33$ & $+0.04\pm0.30$ & $+0.57\pm0.24$ & $+1.35$ \\
ADNI & nnU-Net & $-0.14\pm0.05$ & $+0.02\pm0.04$ & $+0.27\pm0.14$ & $+0.15$ \\
ADNI & SwinUNETR & $+0.38\pm0.05$ & $-0.08\pm0.14$ & $+0.58\pm0.18$ & $+0.88$ \\
ADNI & UNETR & $+0.57\pm0.15$ & $+0.16\pm0.13$ & $+0.48\pm0.25$ & $+1.21$ \\
ADNI & 3D U-Net & $+0.66\pm0.71$ & $+0.30\pm0.18$ & $+0.61\pm0.12$ & $+1.57$ \\
HFH & nnU-Net & $-0.14\pm0.06$ & $+0.08\pm0.60$ & $-0.20\pm0.75$ & $-0.25$ \\
HFH & SwinUNETR & $-0.34\pm0.18$ & $-0.32\pm0.10$ & $-0.17\pm0.42$ & $-0.84$ \\
HFH & UNETR & $+0.61\pm0.22$ & $+0.73\pm0.26$ & $+0.79\pm0.35$ & $+2.14$ \\
HFH & 3D U-Net & $+0.02\pm0.08$ & $-0.04\pm0.07$ & $+0.02\pm0.04$ & $-0.01$ \\
\bottomrule
\end{tabular}
\caption{Conditional Shapley contributions in Dice percentage points with $B$ always included. Means and SDs use three seed-averaged folds. Contributions sum to the all-term objective minus $B$ alone, up to rounding. The allocation covers the calibrated training recipes, including their activation policies.}
\label{tab:conditional-shapley}
\end{table*}

\end{minipage}\par

\begingroup
\renewcommand{\arraystretch}{0.90}
\captionsetup[table]{skip=4pt}
\renewenvironment{table*}[1][]{%
  \par\addvspace{4pt}\noindent\begin{minipage}{\textwidth}\captionsetup{type=table}%
}{\end{minipage}\par\addvspace{4pt}}
\par\noindent\begin{minipage}{\textwidth}
\section{Complete MedSAM3 Comparisons}
\label{app:adapt}
This section examines how the fourteen objective combinations affect MedSAM3 adaptation across all four datasets. Tables~\ref{tab:msd-adapt}--\ref{tab:hfh-adapt} report validation Dice, mean paired gains against the corresponding baseline, and the number of positive differences among the nine matched partition--seed pairs. Together, these quantities describe improvement magnitude and consistency across runs.

\vspace{0.6\baselineskip}
\subsection{MSD}
Table~\ref{tab:msd-adapt} reports the complete MSD adaptation comparison. All thirteen constrained objectives achieve higher mean validation Dice than their matched controls, with the highest mean obtained using all four constraints. The $B$ and $B+E$ objectives use their matched control with mean Dice 74.93\%; the remaining constrained objectives use their matched control with mean Dice 76.34\%.
\begin{table*}[t]
\centering\small
\setlength{\tabcolsep}{4pt}
\begin{tabular}{@{}lrrrrr@{}}
\toprule
\textbf{Added terms} & \textbf{Matched baseline} & \textbf{Validation} & \textbf{$\Delta$ (pp)} & \textbf{Positive} & \textbf{Training} \\
\midrule
Baseline & $76.34\pm1.64$ & $76.34\pm1.64$ & $+0.00$ & --- & 81.00 \\
$+B$ & $76.34\pm2.18$ & $78.76\pm0.36$ & $+2.42$ & 8/9 & 83.82 \\
$+S$ & $76.34\pm1.64$ & $76.96\pm2.55$ & $+0.62$ & 6/9 & 81.49 \\
$+B+S$ & $76.34\pm1.64$ & $80.60\pm1.20$ & $+4.26$ & 9/9 & 85.29 \\
$+B+E$ & $76.34\pm2.18$ & $80.12\pm1.21$ & $+3.78$ & 9/9 & 85.80 \\
$+B+E+S$ & $76.34\pm1.64$ & $81.02\pm1.49$ & $+4.68$ & 9/9 & 86.44 \\
$+D$ & $76.34\pm1.64$ & $78.90\pm1.45$ & $+2.56$ & 8/9 & 84.21 \\
$+B+D$ & $76.34\pm1.64$ & $80.45\pm0.90$ & $+4.10$ & 9/9 & 85.58 \\
$+E+D$ & $76.34\pm1.64$ & $80.74\pm1.50$ & $+4.39$ & 9/9 & 85.84 \\
$+S+D$ & $76.34\pm1.64$ & $79.84\pm1.00$ & $+3.49$ & 9/9 & 84.53 \\
$+B+E+D$ & $76.34\pm1.64$ & $80.95\pm1.53$ & $+4.60$ & 9/9 & 86.29 \\
$+B+S+D$ & $76.34\pm1.64$ & $81.09\pm1.21$ & $+4.75$ & 9/9 & 86.01 \\
$+E+S+D$ & $76.34\pm1.64$ & $81.28\pm1.42$ & $+4.94$ & 9/9 & 86.40 \\
$+B+E+S+D$ & $76.34\pm1.64$ & $81.73\pm1.43$ & $+5.38$ & 9/9 & 86.88 \\
\bottomrule
\end{tabular}
\caption{Results for MedSAM3 trained for 200 updates and evaluated on MSD. The $\pm$ is SD across three seed-averaged fold means.}
\label{tab:msd-adapt}
\end{table*}

\end{minipage}\par

\par\noindent\begin{minipage}{\textwidth}
\vspace{0.6\baselineskip}
\subsection{ADNI}
Table~\ref{tab:adni-adapt} reports the complete ADNI adaptation comparison. All thirteen constrained objectives achieve higher mean validation Dice than the baseline. The highest mean is obtained with $E+S+D$, which improves Dice in all nine matched partition--seed pairs.
\begin{table*}[t]
\centering\small
\setlength{\tabcolsep}{4pt}
\begin{tabular}{@{}lrrrrr@{}}
\toprule
\textbf{Added terms} & \textbf{Matched baseline} & \textbf{Validation} & \textbf{$\Delta$ (pp)} & \textbf{Positive} & \textbf{Training} \\
\midrule
Baseline & $77.32\pm1.95$ & $77.32\pm1.95$ & $+0.00$ & --- & 90.62 \\
$+B$ & $77.32\pm1.95$ & $79.08\pm2.81$ & $+1.75$ & 8/9 & 91.78 \\
$+S$ & $77.32\pm1.95$ & $78.22\pm2.03$ & $+0.90$ & 9/9 & 91.12 \\
$+B+S$ & $77.32\pm1.95$ & $80.36\pm2.10$ & $+3.03$ & 9/9 & 92.48 \\
$+B+E$ & $77.32\pm1.95$ & $79.24\pm2.33$ & $+1.91$ & 7/9 & 92.08 \\
$+B+E+S$ & $77.32\pm1.95$ & $80.65\pm1.84$ & $+3.33$ & 9/9 & 93.79 \\
$+D$ & $77.32\pm1.95$ & $79.09\pm2.64$ & $+1.77$ & 8/9 & 91.66 \\
$+B+D$ & $77.32\pm1.95$ & $80.18\pm2.28$ & $+2.85$ & 9/9 & 92.61 \\
$+E+D$ & $77.32\pm1.95$ & $79.69\pm2.79$ & $+2.37$ & 9/9 & 92.59 \\
$+S+D$ & $77.32\pm1.95$ & $79.23\pm2.34$ & $+1.91$ & 9/9 & 92.00 \\
$+B+E+D$ & $77.32\pm1.95$ & $79.84\pm2.48$ & $+2.51$ & 9/9 & 93.05 \\
$+B+S+D$ & $77.32\pm1.95$ & $80.38\pm1.99$ & $+3.06$ & 9/9 & 92.73 \\
$+E+S+D$ & $77.32\pm1.95$ & $80.85\pm2.05$ & $+3.53$ & 9/9 & 93.86 \\
$+B+E+S+D$ & $77.32\pm1.95$ & $80.74\pm2.05$ & $+3.42$ & 9/9 & 93.74 \\
\bottomrule
\end{tabular}
\caption{Results for MedSAM3 trained for 200 updates and evaluated on ADNI. The $\pm$ is SD across three seed-averaged fold means.}
\label{tab:adni-adapt}
\end{table*}

\end{minipage}\par
\newpage

\par\noindent\begin{minipage}{\textwidth}
\vspace{0.6\baselineskip}
\subsection{MNI-HISUB25}
\label{app:mni-adapt}
Table~\ref{tab:mni-adapt} reports the complete adaptation comparison using mean Dice across the three hippocampal subfields. Twelve of the thirteen constrained objectives improve mean validation Dice, with the highest mean obtained using all four constraints. Section~\ref{app:mni} examines the corresponding subfield changes, and Section~\ref{app:errors} reports their consistency across partitions and seeds.
\begin{table*}[t]
\centering\small
\setlength{\tabcolsep}{4pt}
\begin{tabular}{@{}lrrrrr@{}}
\toprule
\textbf{Added terms} & \textbf{Matched baseline} & \textbf{Validation} & \textbf{$\Delta$ (pp)} & \textbf{Positive} & \textbf{Training} \\
\midrule
Baseline & $70.72\pm2.15$ & $70.72\pm2.15$ & +0.00 & --- & 77.90 \\
$+B$ & $70.72\pm2.15$ & $74.17\pm1.19$ & +3.45 & 9/9 & 80.56 \\
$+S$ & $70.72\pm2.15$ & $69.91\pm2.38$ & -0.80 & 4/9 & 77.56 \\
$+B+S$ & $70.72\pm2.15$ & $74.74\pm1.72$ & +4.02 & 9/9 & 81.13 \\
$+B+E$ & $70.72\pm2.15$ & $74.64\pm1.70$ & +3.92 & 9/9 & 81.83 \\
$+B+E+S$ & $70.72\pm2.15$ & $75.02\pm1.48$ & +4.30 & 9/9 & 82.30 \\
$+D$ & $70.72\pm2.15$ & $74.08\pm1.79$ & +3.37 & 9/9 & 80.84 \\
$+B+D$ & $70.72\pm2.15$ & $75.23\pm1.57$ & +4.51 & 9/9 & 81.77 \\
$+E+D$ & $70.72\pm2.15$ & $75.00\pm1.87$ & +4.28 & 9/9 & 82.21 \\
$+S+D$ & $70.72\pm2.15$ & $74.06\pm1.87$ & +3.34 & 9/9 & 80.88 \\
$+B+E+D$ & $70.72\pm2.15$ & $75.34\pm1.57$ & +4.62 & 9/9 & 82.30 \\
$+B+S+D$ & $70.72\pm2.15$ & $75.26\pm1.27$ & +4.54 & 9/9 & 81.84 \\
$+E+S+D$ & $70.72\pm2.15$ & $75.16\pm1.75$ & +4.45 & 9/9 & 82.40 \\
$+B+E+S+D$ & $70.72\pm2.15$ & $75.65\pm1.55$ & +4.94 & 9/9 & 82.71 \\
\bottomrule
\end{tabular}
\caption{Results for MedSAM3 trained for 400 updates and evaluated on MNI. The $\pm$ is SD across three seed-averaged fold means.}
\label{tab:mni-adapt}
\end{table*}

\end{minipage}\par

\par\noindent\begin{minipage}{\textwidth}
\vspace{0.6\baselineskip}
\subsection{HFH}
Table~\ref{tab:hfh-adapt} reports the complete HFH adaptation comparison. Nine of the thirteen constrained objectives improve mean validation Dice. The highest mean is obtained with $S+D$, reaching 73.01\% compared with 69.06\% for the baseline, with improvements in eight of nine matched pairs. Section~\ref{app:errors} details the variation across partitions.
\begin{table*}[t]
\centering\small
\setlength{\tabcolsep}{4pt}
\begin{tabular}{@{}lrrrr@{}}
\toprule
\textbf{Added terms} & \textbf{Matched baseline} & \textbf{Validation} & \textbf{$\Delta$ (pp)} & \textbf{Positive} \\
\midrule
Baseline & $69.06\pm0.32$ & $69.06\pm0.32$ & +0.00 & --- \\
$+B$ & $69.06\pm0.32$ & $68.91\pm2.32$ & -0.15 & 3/9 \\
$+S$ & $69.06\pm0.32$ & $70.41\pm4.06$ & +1.35 & 7/9 \\
$+B+S$ & $69.06\pm0.32$ & $70.22\pm3.25$ & +1.16 & 8/9 \\
$+B+E$ & $69.06\pm0.32$ & $64.14\pm3.37$ & -4.92 & 3/9 \\
$+B+E+S$ & $69.06\pm0.32$ & $70.91\pm3.73$ & +1.85 & 4/9 \\
$+D$ & $69.06\pm0.32$ & $68.66\pm8.34$ & -0.40 & 7/9 \\
$+B+D$ & $69.06\pm0.32$ & $68.04\pm7.76$ & -1.02 & 5/9 \\
$+E+D$ & $69.06\pm0.32$ & $72.31\pm1.74$ & +3.25 & 8/9 \\
$+S+D$ & $69.06\pm0.32$ & $73.01\pm2.17$ & +3.95 & 8/9 \\
$+B+E+D$ & $69.06\pm0.32$ & $69.62\pm1.29$ & +0.56 & 5/9 \\
$+B+S+D$ & $69.06\pm0.32$ & $71.83\pm2.28$ & +2.77 & 7/9 \\
$+E+S+D$ & $69.06\pm0.32$ & $71.42\pm2.42$ & +2.36 & 6/9 \\
$+B+E+S+D$ & $69.06\pm0.32$ & $72.15\pm3.52$ & +3.09 & 7/9 \\
\bottomrule
\end{tabular}
\caption{Results for MedSAM3 trained for 125 updates and evaluated on HFH. The $\pm$ is SD across three seed-averaged fold means.}
\label{tab:hfh-adapt}
\end{table*}

\end{minipage}\par
\endgroup

\newpage
\begingroup
\renewcommand{\arraystretch}{0.85}
\captionsetup[table]{skip=4pt}
\renewenvironment{table*}[1][]{%
  \par\addvspace{2pt}\noindent\begin{minipage}{\textwidth}\captionsetup{type=table}%
}{\end{minipage}\par\addvspace{2pt}}
\captionsetup[figure]{skip=4pt}
\renewenvironment{figure*}[1][]{%
  \par\addvspace{2pt}\noindent\begin{minipage}{\textwidth}\captionsetup{type=figure}%
}{\end{minipage}\par\addvspace{2pt}}
\section{Paired Variation and Error Tradeoffs}
\label{app:errors}

\begin{figure*}[t]
\centering
\includegraphics[width=.92\textwidth]{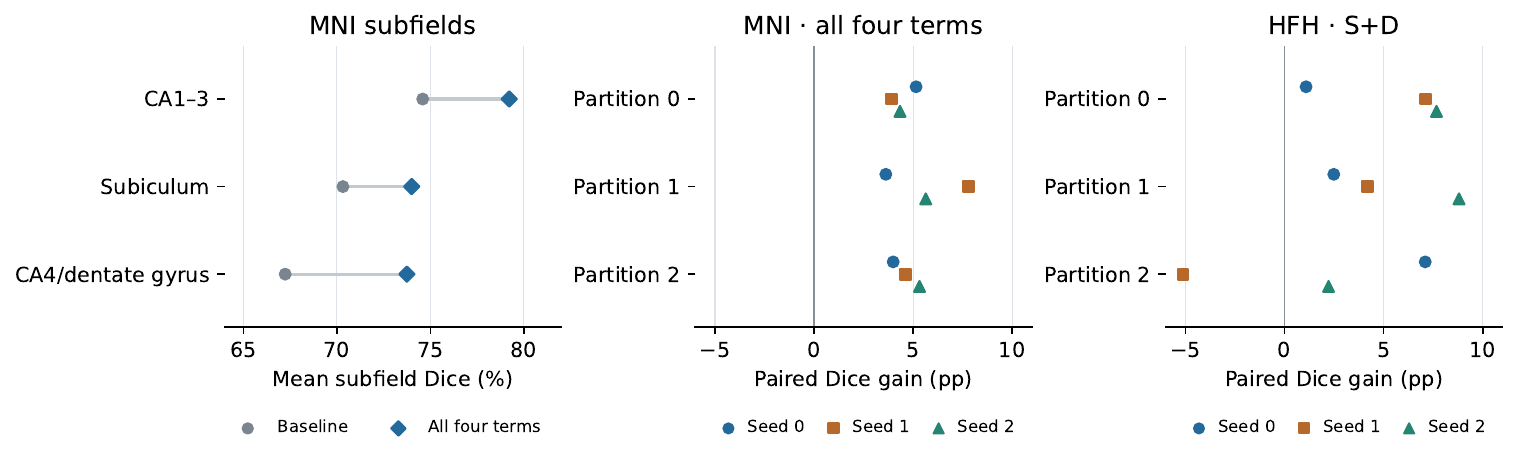}
\caption{MedSAM3 adaptation on MNI and HFH. Left, mean Dice for each MNI subfield at baseline and with all four constraints. Center and right, changes in validation Dice for the selected objective against its matched baseline in each partition and seed. MNI used all four constraints for 400 updates, and HFH used $S+D$ for 125 updates.}
\label{fig:mni-adaptation-pairs}
\end{figure*}

\subsection{Variation across partitions and seeds}
To assess whether improvements in mean Dice persist across partitions and optimization seeds, we examine each selected objective against its matched baseline.
Table~\ref{tab:folds} reports partition-mean gains and the number of
improving matched seed pairs for the objectives highlighted in the
main text. For HFH MedSAM3 with $S+D$, mean paired gains were positive across all three partitions, ranging from 1.40 to 5.30 percentage points. The center and right panels of Figure~\ref{fig:mni-adaptation-pairs} show the individual paired gains for MNI and HFH MedSAM3.
All twenty selected dataset--model comparisons have positive mean gains in each of their three partitions. Sixteen improve Dice in all nine matched runs, and the remaining four improve in eight of nine. The partition-level gains show how the magnitude of improvement varies across data splits.
\begin{table*}[t]
\centering\small
\setlength{\tabcolsep}{4pt}
\begin{tabular}{@{}lllrrrl@{}}
\toprule
\textbf{Data} & \textbf{Model} & \textbf{Terms} & \textbf{$\Delta$} & \textbf{SD} & \textbf{Positive} & \textbf{Partition gains} \textbf{(pp)} \\
\midrule
MSD & nnU-Net & $B+S+D$ & +10.15 & 4.87 & 9/9 & +15.66 / +6.41 / +8.39 \\
MSD & SwinUNETR & $B+E+S+D$ & +11.97 & 0.72 & 9/9 & +11.63 / +12.79 / +11.47 \\
MSD & UNETR & $B+E+S$ & +5.35 & 0.81 & 9/9 & +4.66 / +6.24 / +5.16 \\
MSD & 3D U-Net & $B+E+D$ & +6.17 & 0.52 & 9/9 & +5.92 / +6.77 / +5.81 \\
MNI & nnU-Net & $B+E+S+D$ & +0.92 & 0.56 & 8/9 & +0.98 / +0.33 / +1.45 \\
MNI & SwinUNETR & $B+E+D$ & +1.59 & 0.12 & 9/9 & +1.50 / +1.55 / +1.73 \\
MNI & UNETR & $B+E+D$ & +1.07 & 0.02 & 9/9 & +1.05 / +1.06 / +1.09 \\
MNI & 3D U-Net & $B+E+S+D$ & +6.57 & 0.77 & 9/9 & +5.86 / +6.47 / +7.39 \\
ADNI & nnU-Net & $B+S+D$ & +1.03 & 0.17 & 9/9 & +1.19 / +1.05 / +0.86 \\
ADNI & SwinUNETR & $B+E+D$ & +4.31 & 0.86 & 9/9 & +5.18 / +4.27 / +3.46 \\
ADNI & UNETR & $B+E+S+D$ & +4.20 & 0.98 & 9/9 & +5.33 / +3.70 / +3.56 \\
ADNI & 3D U-Net & $B+E+D$ & +5.54 & 0.58 & 9/9 & +6.18 / +5.42 / +5.03 \\
HFH & nnU-Net & $E+D$ & +1.70 & 1.03 & 8/9 & +2.77 / +0.72 / +1.60 \\
HFH & SwinUNETR & $B+S+D$ & +2.34 & 0.69 & 8/9 & +2.09 / +1.82 / +3.13 \\
HFH & UNETR & $B+D$ & +6.21 & 1.52 & 9/9 & +7.19 / +6.98 / +4.46 \\
HFH & 3D U-Net & $B+E+D$ & +5.06 & 2.15 & 9/9 & +6.20 / +6.40 / +2.58 \\
MSD & MedSAM3 & $B+E+S+D$ & +5.38 & 0.56 & 9/9 & +4.74 / +5.71 / +5.71 \\
ADNI & MedSAM3 & $E+S+D$ & +3.53 & 0.22 & 9/9 & +3.36 / +3.77 / +3.46 \\
MNI & MedSAM3 & $B+E+S+D$ & +4.94 & 0.66 & 9/9 & +4.47 / +5.69 / +4.65 \\
HFH & MedSAM3 & $S+D$ & +3.95 & 2.21 & 8/9 & +5.30 / +5.15 / +1.40 \\
\bottomrule
\end{tabular}
\caption{Paired Dice gains for the selected objectives. The final column reports the mean gain in each of the three partitions, averaging over optimization seeds. SD is the sample standard deviation across these three partition means. \textit{Positive} counts the improving runs among the nine matched partition--seed pairs. Seeds capture optimization variability within a fixed partition, while partition means summarize variability across data splits.}
\label{tab:folds}
\end{table*}

\subsection{Error decomposition}
\enlargethispage{\baselineskip}We decompose errors for the combination with the highest mean validation Dice in each model--dataset comparison, using its matched baseline (Table~\ref{tab:errors}).
This analysis explains the error trade-offs underlying the improvements highlighted in the main text.
For this error decomposition, false negatives
are reference foreground predicted as background; false positives
are reference background predicted as foreground. Foreground-class
swaps are kept separate. On MSD these are anterior/posterior exchanges;
on MNI they sum all off-diagonal exchanges among the three subfields.
They do not apply to the binary ADNI and HFH tasks. \newpage Counts cover the entire
validation grid, including locations outside supervised bands.
Conventional and MNI/HFH MedSAM3 records pool counts over validation crops within a run. MSD and ADNI MedSAM3 records contain per-crop means. We average seeds
within folds and then folds equally before computing relative count
changes against the corresponding baseline. Raw counts should not
be compared across these reporting units or datasets.
The error decomposition distinguishes recovery of missed tissue, removal of excess foreground, and correction of internal class assignments. Higher Dice can accompany different combinations of these changes; \textit{e.g.}, MSD MedSAM3 reduces missed foreground and anterior/posterior swaps while increasing excess foreground, whereas HFH MedSAM3 reduces both missed and excess foreground.
\begin{table*}[t]
\centering\small
\setlength{\tabcolsep}{4pt}
\begin{tabular}{@{}lllrrr@{}}
\toprule
\textbf{Data} & \textbf{Model} & \textbf{Terms} & \textbf{FN (\%)} & \textbf{FP (\%)} & \textbf{Swaps (\%)} \\
\midrule
MSD & nnU-Net & $B+S+D$ & -33.5 & +4.5 & -10.8 \\
MSD & SwinUNETR & $B+E+S+D$ & +258.8 & -59.9 & -6.2 \\
MSD & UNETR & $B+E+S$ & +82.0 & -23.8 & -8.2 \\
MSD & 3D U-Net & $B+E+D$ & +106.7 & -42.2 & -2.6 \\
MNI & nnU-Net & $B+E+S+D$ & -6.7 & -9.1 & -1.5 \\
MNI & SwinUNETR & $B+E+D$ & +36.7 & -43.4 & -3.4 \\
MNI & UNETR & $B+E+D$ & +7.3 & -13.1 & -2.7 \\
MNI & 3D U-Net & $B+E+S+D$ & +192.7 & -49.6 & -3.0 \\
ADNI & nnU-Net & $B+S+D$ & -2.7 & -7.0 & -- \\
ADNI & SwinUNETR & $B+E+D$ & +28.2 & -27.0 & -- \\
ADNI & UNETR & $B+E+S+D$ & +46.1 & -27.3 & -- \\
ADNI & 3D U-Net & $B+E+D$ & +34.5 & -34.3 & -- \\
HFH & nnU-Net & $E+D$ & -7.7 & +0.2 & -- \\
HFH & SwinUNETR & $B+S+D$ & +3.8 & -24.0 & -- \\
HFH & UNETR & $B+D$ & +47.7 & -48.2 & -- \\
HFH & 3D U-Net & $B+E+D$ & +58.3 & -36.6 & -- \\
\midrule
MSD & MedSAM3 & $B+E+S+D$ & -36.0 & +40.7 & -20.7 \\
MNI & MedSAM3 & $B+E+S+D$ & -50.0 & +71.0 & +42.4 \\
ADNI & MedSAM3 & $E+S+D$ & -24.0 & +26.2 & -- \\
HFH & MedSAM3 & $S+D$ & -1.8 & -30.0 & -- \\
\bottomrule
\end{tabular}
\caption{In this table we report each combination which maximizes mean validation Dice within its model dataset comparison. Negative values indicate fewer errors, FN and FP concern whole-foreground membership; swaps exchange foreground classes (anterior/posterior on MSD and any two subfields on MNI). MSD and ADNI adaptation counts are per-volume means. Seeds and folds are averaged before computing percentage changes. ``--'' is used to denote data unavailability (swaps do not apply to the binary ADNI and HFH tasks). }
\label{tab:errors}
\end{table*}

\makeatletter
\renewcommand\paragraph{\@startsection{paragraph}{4}{\z@}{.5ex plus .2ex minus .1ex}{-1em}{\normalfont\normalsize\bfseries}}
\makeatother
\section{MNI Subfield Detail}
\label{app:mni}
MNI-HISUB25 requires both delineating the hippocampus and assigning its voxels to three subfields. For each model, we analyse the combination with the highest mean validation Dice across the three subfields. Table~\ref{tab:mni-classes} reports Dice for each subfield and for their foreground union, which measures whole-hippocampus overlap after merging the subfield labels. Union Dice measures whole-hippocampus overlap without distinguishing subfields, whereas subfield Dice reflects both foreground membership and class assignment. Table~\ref{tab:errors} reports internal label swaps separately.
\paragraph{Models trained from scratch.}
The selected objectives improve union Dice for all four architectures trained from scratch. Subfield changes vary across architectures, which motivates reporting the individual class scores alongside the whole-hippocampus result.
\begin{table*}[t]
\centering\small
\setlength{\tabcolsep}{4pt}
\begin{tabular}{@{}llrrrr@{}}
\toprule
\textbf{Model} & \textbf{Terms} & \textbf{CA1--3} & \textbf{Subiculum} & \textbf{CA4/DG} & \textbf{Union} \\
\midrule
nnU-Net & -- & 77.56 & 75.07 & 75.32 & 86.42 \\
nnU-Net & $B+E+S+D$ & 79.11 & 75.76 & 75.85 & 87.49 \\
SwinUNETR & -- & 74.85 & 71.30 & 76.84 & 84.07 \\
SwinUNETR & $B+E+D$ & 77.08 & 73.92 & 76.77 & 86.54 \\
UNETR & -- & 71.21 & 70.43 & 55.34 & 81.34 \\
UNETR & $B+E+D$ & 71.52 & 70.89 & 57.76 & 82.20 \\
3D U-Net & -- & 68.33 & 62.05 & 56.05 & 74.25 \\
3D U-Net & $B+E+S+D$ & 75.09 & 70.31 & 60.76 & 82.46 \\
\bottomrule
\end{tabular}
\caption{MNI classwise and whole-hippocampus union Dice (\%) for baseline and selected objective. Macro foreground Dice averages the three subfields; union Dice removes internal class distinctions and is not interchangeable with that primary metric.}
\label{tab:mni-classes}
\end{table*}

\paragraph{MedSAM3 adaptation.}
With all four constraints, mean Dice increases from 74.59\% to 79.21\% for CA1--3, from 70.32\% to 74.00\% for subiculum, and from 67.24\% to 73.74\% for CA4/dentate gyrus. The left panel of Figure~\ref{fig:mni-adaptation-pairs} shows these subfield means; Table~\ref{tab:mni-adapt} retains all objective-level comparisons.

\endgroup
\newpage
\section{Annotation-Derived Target Details}
\label{app:target-details}
This section shows how a reference annotation generates the spatial targets used by the four auxiliary losses. Figure~\ref{fig:targets} presents boundary bands, neighboring-label transitions, signed distances, and depth weights on the same annotation, allowing their spatial roles to be compared directly. The accompanying details specify how the illustrative annotations were selected and how their spatial targets were constructed.
\paragraph{Selection of illustrative annotations.}
For each dataset shown, we selected the first case in lexicographic order whose slice with the largest foreground area along source axis 2 contained one four-connected foreground component and no enclosed background hole. This reference-only display rule
selects MSD hippocampus\_007 (slice 17), MNI hippocampus\_mni\_s07\_L
(slice 14), and ADNI hippocampus\_adni\_10007\_L (slice 17), with
zero-based indices. The examples are selected solely from reference annotations using a fixed rule, providing reproducible illustrations of target construction.
All fields use the unchanged full 3D masks; displayed slices retain
the source-grid orientation. The enlargement is a 16-voxel square
centered, with clipping at image borders, on the in-plane boundary
voxel nearest the foreground centroid.

\paragraph{Target construction.}
Figure~\ref{fig:targets} uses the same MSD example to show $B,E,S,D$.
The boundary and edge targets concern the foreground union; the
signed-distance map concerns the anterior class. The depth field uses
physical coordinates for this MSD example. Figure~\ref{fig:morphology} illustrates one- and two-step operations on a synthetic mask. Figure~\ref{fig:bands} shows the bands obtained after two iterations on each reference annotation.
\begin{figure*}[t]
\centering
\includegraphics[width=.80\textwidth]{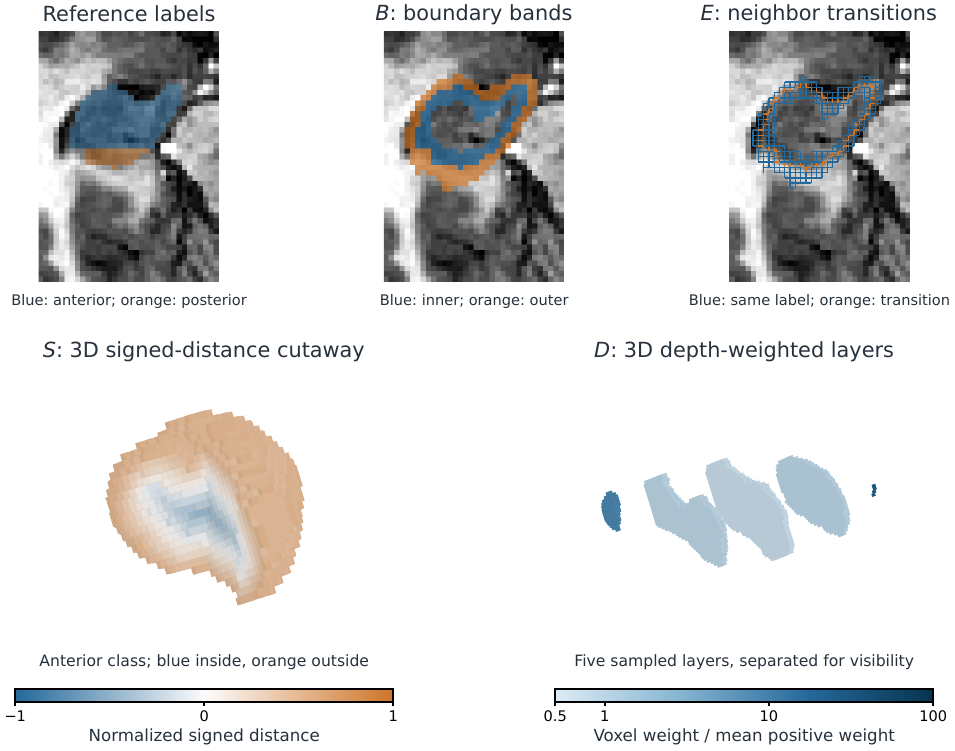}
\caption{Annotation-derived targets on one actual MSD crop. All fields are computed from the full 3D reference mask. Top: the source-axis-two slice with largest foreground area. Reference: anterior (blue), posterior (orange). $B$: inner (blue) and outer (orange) union bands. $E$: in-plane pairs with equal (blue) or changing (orange) union labels; through-plane pairs also contribute in training. Bottom: $S$ shows a 3D cutaway of the anterior-class signed-distance field, negative inside and positive outside, clipped and normalized by eight voxel units. $D$ shows five sampled depth layers, separated along the normal for visibility; color denotes voxel weight relative to the mean positive weight on a log scale. All layers contribute to the weight calculation; cutaway and separation affect only the display.}
\label{fig:targets}
\end{figure*}

\newpage
\begingroup
\linespread{1}\selectfont
\makeatletter
\makeatother
\captionsetup[figure]{skip=4pt}
\renewenvironment{figure*}[1][]{%
  \par\addvspace{2pt}\noindent\begin{minipage}{\textwidth}\captionsetup{type=figure}%
}{\end{minipage}\par\addvspace{2pt}}
\section{Understanding the Depth Construction}
\label{app:geometry}
Depth weighting redistributes supervision across layers so that densely populated layers do not dominate solely because they contain more voxels. This section explains how the reference annotation defines those layers and how their voxel counts determine their contributions to the loss.

\paragraph{Reference plane and depth layers.}
Depth weighting requires a reproducible rule for grouping voxels into layers. We position the reference plane at the foreground centroid and align it with the foreground's principal axis, so that it follows the structure's longitudinal direction. To fix the plane's orientation, we project the reference direction perpendicular to that axis and use the resulting direction as the plane normal (Figure~\ref{fig:depth}). Each selected voxel is assigned to a layer of width two according to its signed perpendicular distance from the plane. Thus, the layers extend along the structure and are stacked in the depth direction. We retain all foreground voxels and nearby background voxels. The radius covers foreground/background confusions observed in exploratory runs across datasets, enabling supervision of missed tissue and excess foreground. Their combined count in each layer determines the weights described below. We use the same depth-weighting construction across datasets. MSD and HFH inputs retain verified physical spacing, so distances are measured in millimetres. The ADNI and MNI-HISUB25 pipelines use source-array coordinates without a verified physical mapping in the processed inputs; we therefore compute distances in grid units rather than assign an unsupported physical scale. The layer width of two and neighborhood radius of eight are expressed in these respective units.

\paragraph{Layer weighting and geometric checks.}
Layers containing at least 64 selected voxels receive equal total weight; smaller layers receive proportionally reduced weight. For example, layers containing 32, 128, and 256 selected voxels receive 20\%, 40\%, and 40\% of the total weight, respectively. Averaging within each layer gives individual voxels in less populated layers greater influence.
If the principal axis is almost parallel to the reference
axis, the projected normal is poorly conditioned; the
geometry implementation checks that condition rather than silently
assigning an arbitrary anatomical plane. 

\begin{figure*}[t]
\centering
\includegraphics[width=.84\textwidth]{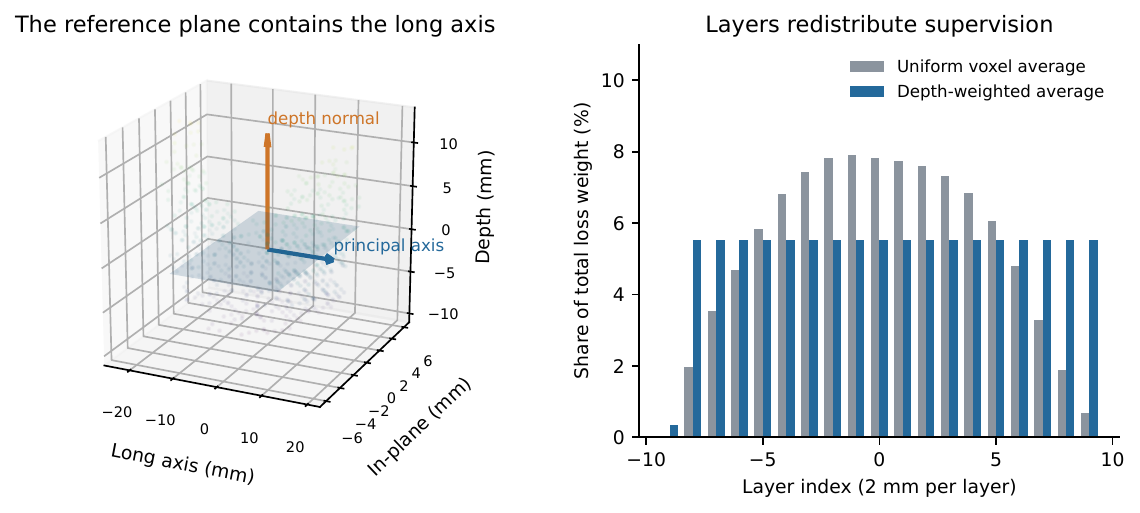}
\caption{Depth supervision on the same MSD annotation used in
Figure~\ref{fig:targets}. Left: reference foreground points, the
longitudinal plane, principal axis (blue) and depth normal (orange),
using coordinates centered at the foreground centroid. Right:
the fraction of total weight assigned to each layer under uniform
voxel averaging versus the implemented depth weighting. The panels illustrate how the annotation determines the reference plane
and redistributes supervision across layers.}
\label{fig:depth}
\end{figure*}

\section{Qualitative Results: Improvements and Failures}
\label{app:qualitative}
We show examples of output masks from MedSAM3 on MSD and ADNI and from 3D U-Net on MNI-HISUB25 and HFH, comparing baseline and constrained predictions with the reference annotations. For each dataset, we show the smallest and largest paired Dice changes within the selected run. All panels in each comparison show the same slice; Dice scores are computed over the full volume.
\paragraph{Reproduction protocol.}
For each dataset, we reproduced the configuration of the original run pair with median paired gain, retaining its recorded training and validation sets, initialization, and sampling protocol. The displayed predictions come from these reproduced runs; the quantitative tables summarize the original replicated experiments.
For MSD, the selected original run pair scored 77.55\%/82.47\%
(baseline/constrained) on 46 held-out crops; its reproduction scored
78.63\%/81.87\%. On ADNI, the original pair scored 78.02\%/81.57\%
on 54 crops, and the reproduction scored 77.12\%/80.64\%.

\paragraph{Selection and interpretation of examples.}
Figures~\ref{fig:msd-qual}--\ref{fig:hfh-qual} show these examples and the spatial differences underlying their paired Dice changes.

\endgroup
\par\noindent\begin{minipage}{\textwidth}
\begin{figure*}[t]
\centering
\includegraphics[width=.68\textwidth]{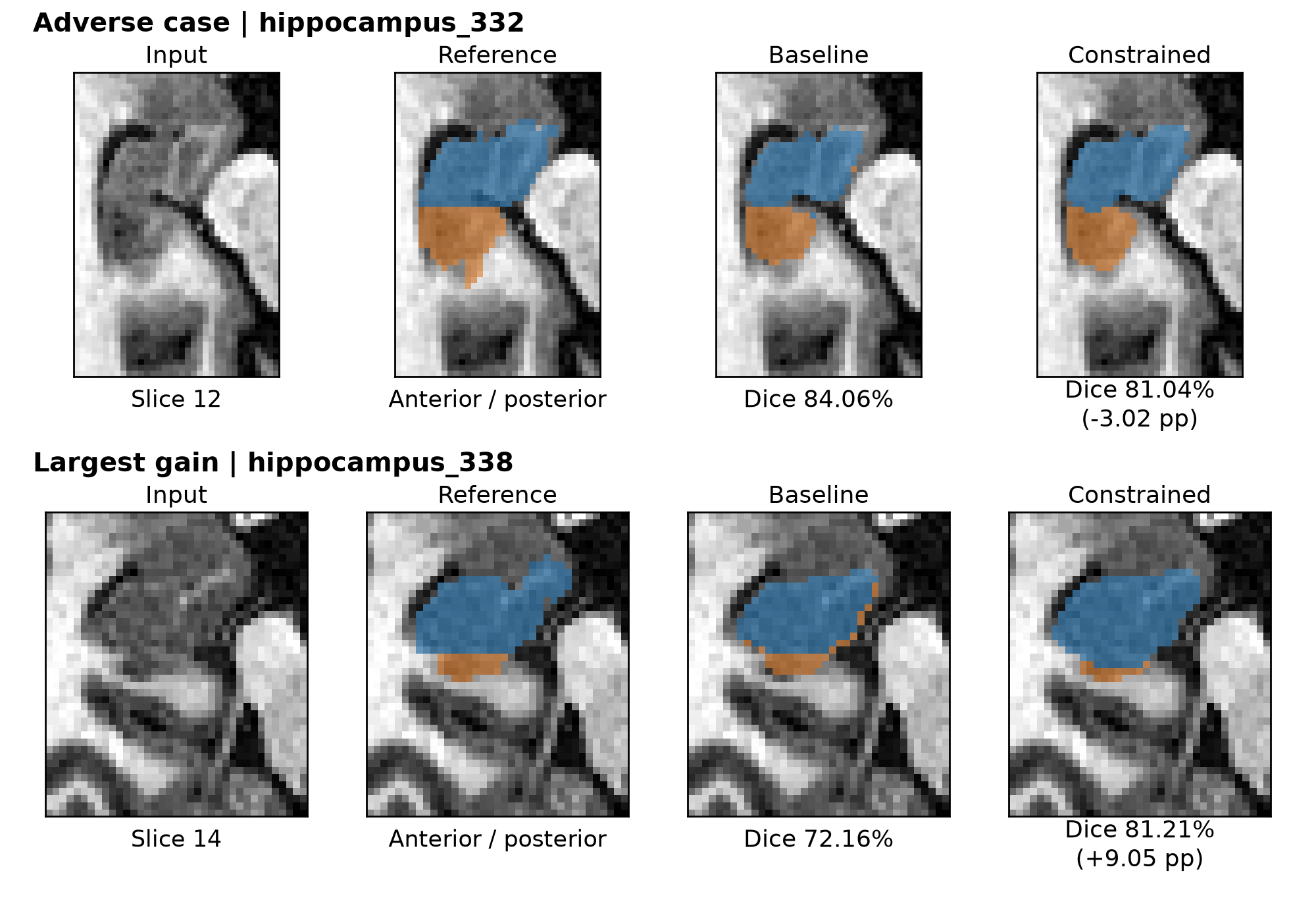}
\caption{MSD MedSAM3 qualitative reproduction: the adverse case
loses 3.02 Dice points and the largest-gain case improves by 9.05.
Blue is anterior hippocampus and orange posterior hippocampus.
The constrained objective is $B+E+S+D$. These examples show the two extremes of paired Dice change within the reproduced run.}
\label{fig:msd-qual}
\end{figure*}

\begin{figure*}[t]
\centering
\includegraphics[width=.68\textwidth]{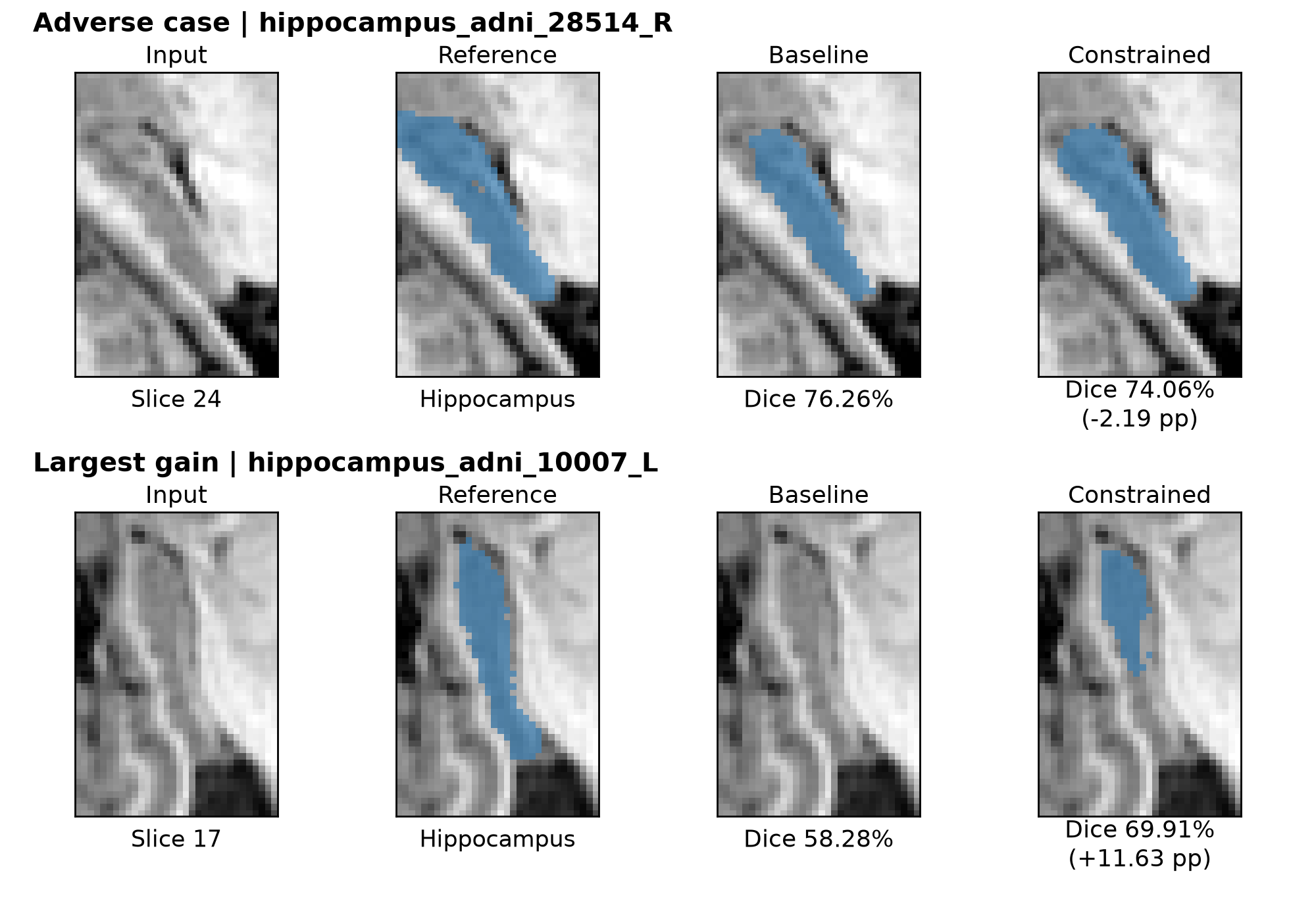}
\caption{ADNI MedSAM3 qualitative reproduction: adverse and
largest-gain cases with the $E+S+D$ objective. Blue marks binary
hippocampal foreground. Reference, baseline and constrained panels
show the same slice; Dice is computed over the full crop. These examples show the two extremes of paired Dice change within the reproduced run.}
\label{fig:adni-qual}
\end{figure*}

\end{minipage}

\newpage
\par\noindent\begin{minipage}{\textwidth}
\begin{figure*}[t]
\centering
\includegraphics[width=.68\textwidth]{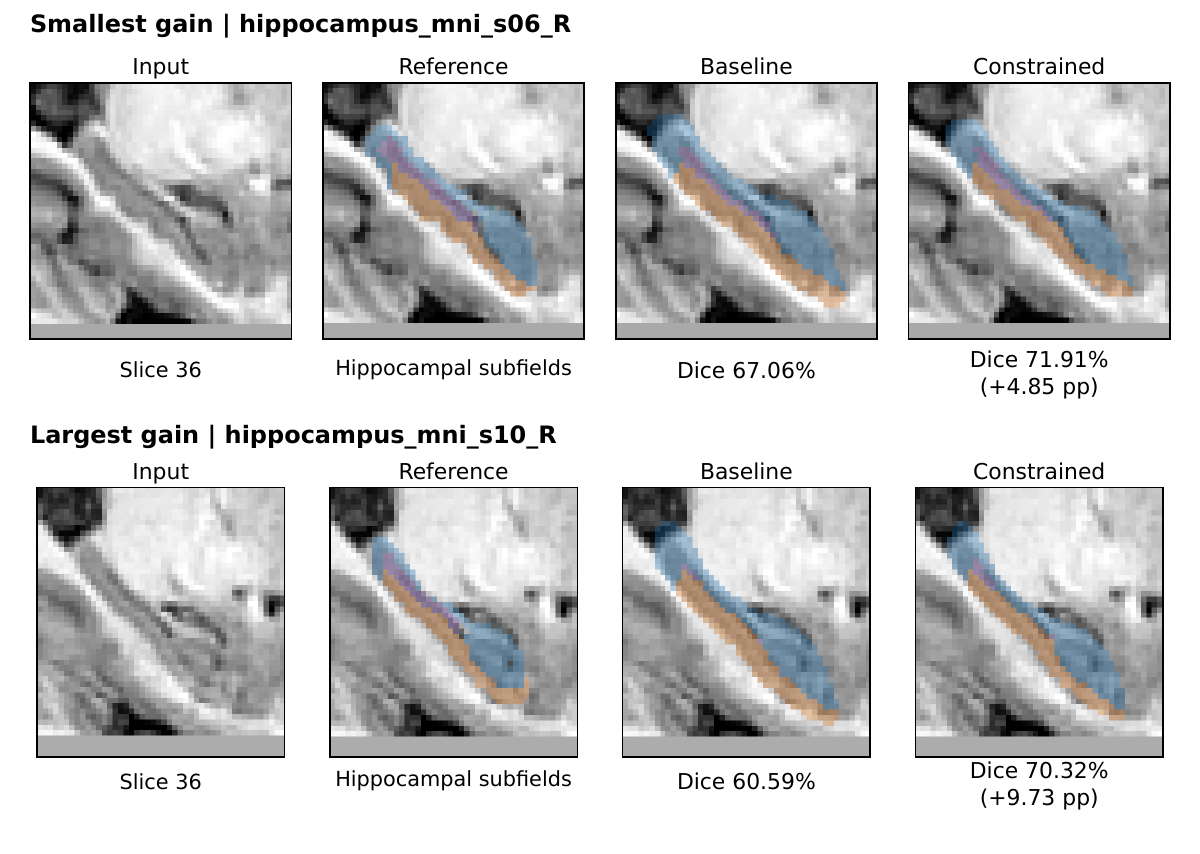}
\caption{MNI-HISUB25 3D U-Net output masks with $B+E+S+D$: smallest- and largest-gain cases from the selected run. Blue denotes CA1--3, orange subiculum, and purple CA4/dentate gyrus. Dice averages the three subfields over the full volume. The reproduced per-case scores match the archived results.}
\label{fig:mni-qual}
\end{figure*}

\begin{figure*}[t]
\centering
\includegraphics[width=.68\textwidth]{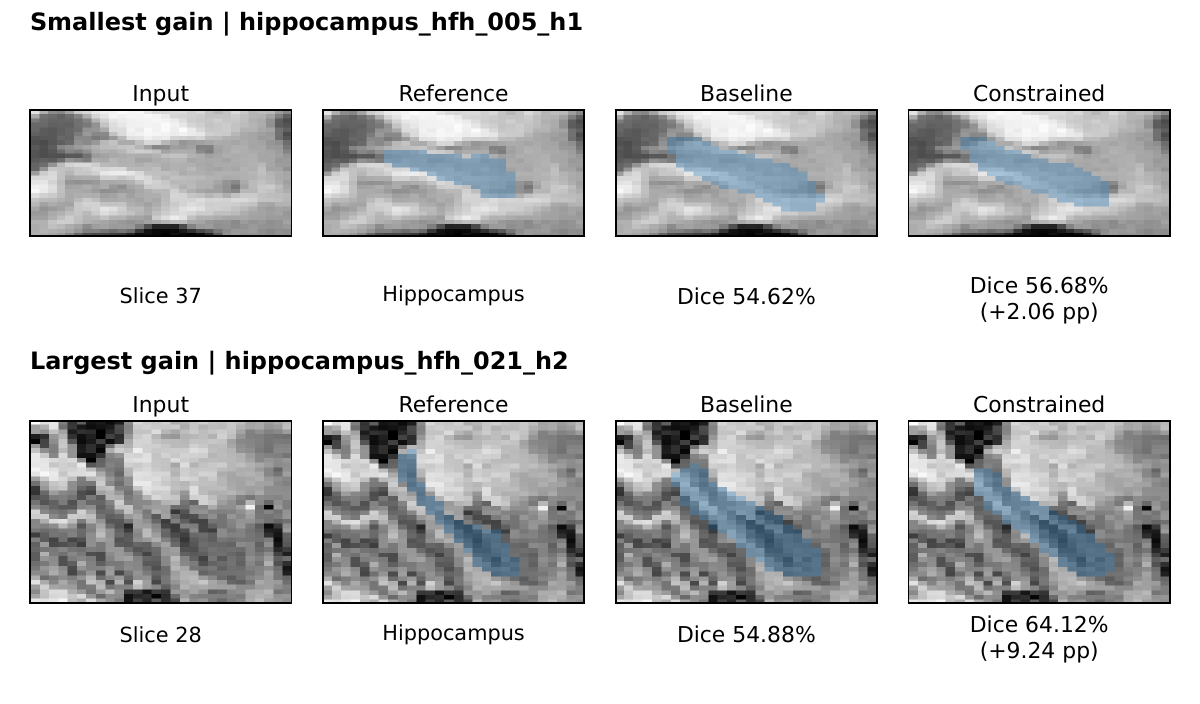}
\caption{HFH 3D U-Net output masks with $B+E+D$: smallest- and largest-gain cases from the selected run. Blue denotes hippocampal foreground. Scores are whole-volume Dice from the displayed reproduction; its mean baseline/constrained Dice is 59.87\%/66.04\%, compared with 61.56\%/66.85\% in the original run.}
\label{fig:hfh-qual}
\end{figure*}
\end{minipage}

\end{document}